\documentclass[letterpaper]{article} 
\usepackage[preprint]{aaai2027}  
\usepackage[hyphens]{url}  
\usepackage{graphicx} 
\usepackage{natbib}  
\usepackage{caption} 
\usepackage{algorithm}
\usepackage{algorithmic}

\usepackage{newfloat}
\usepackage{listings}
\DeclareCaptionStyle{ruled}{labelfont=normalfont,labelsep=colon,strut=off} 
\floatstyle{ruled}
\newfloat{listing}{tb}{lst}{}
\floatname{listing}{Listing}

\usepackage{booktabs}

\usepackage{multirow}
\usepackage[table]{xcolor}
\usepackage{amsmath}
\usepackage{amssymb}

\title{CaL-VCD: Candidate-Aware Localized Visual Contrastive Decoding for Hallucination Mitigation}
\author{
    Robert Chandler\textsuperscript{\rm 1}, Luoxiao Yang\textsuperscript{\rm 2}, Xueli Chen\textsuperscript{\rm 3}, Moi Hoon Yap\textsuperscript{\rm 1}, Xinqi Fan\textsuperscript{\rm 1}
    \thanks{Corresponding author}
}
\affiliations{
    \textsuperscript{\rm 1}School of Computing and Mathematics, Manchester Metropolitan University, Manchester, UK\\
    \textsuperscript{\rm 2}School of Automation and Information Engineering, Xi’an University of Technology, China\\
    \textsuperscript{\rm 3}School of Science and Technology, Hong Kong Metropolitan University, Hong Kong, China\\
    robert.chandler@stu.mmu.ac.uk, luoxiyang2-c@my.cityu.edu.hk, xuchen@hkmu.edu.hk,\\ m.yap@mmu.ac.uk, x.fan@mmu.ac.uk
}

\begin{document}

\maketitle

\begin{abstract}
Large vision-language models (LVLMs) can generate fluent responses containing objects, attributes, or relations unsupported by the input image. Existing visual contrastive decoding methods typically apply a single perturbed visual input to the entire next-token distribution, overlooking that competing candidates may rely on different image regions. This creates a granularity mismatch: candidates supported by distinct visual evidence receive the same distribution-wide correction. We introduce candidate-aware localized visual contrastive decoding (CaL-VCD), a training-free, model-agnostic, candidate-aware decoding method for hallucination mitigation. At each decoding step, CaL-VCD measures candidate-level hesitation from probability variation across selected decoder layers and applies localized calibration only to hesitant candidates. For each selected candidate, it derives a candidate-conditioned visual mask, constructs a localized counterfactual image, and uses the resulting logit change to estimate localized visual sensitivity. An independent visual-null branch further suppresses high-confidence candidates whose probabilities persist under a uniform-gray visual-null input. The two selective adjustments are combined with the original logits while leaving the LVLM parameters unchanged. Across multiple LVLM backbones on CHAIR, POPE, AMBER, MME, and MMHal-Bench, CaL-VCD improves hallucination mitigation over training-free baselines while preserving response quality.
\end{abstract}

\begin{links}
    \link{Code}{https://github.com/mm-air/CaL-VCD}
\end{links}

\section{Introduction}

Large Vision-Language Models (LVLMs) have rapidly advanced the ability of foundation models to interpret visual inputs and generate textual responses, enabling applications such as image captioning, visual question answering, multimodal dialogue, and visual reasoning \citep{alayrac2022flamingo,li2023blip,dai2023instructblip,liu2023visual}. More recent multimodal systems further demonstrate strong general-purpose capabilities across diverse visual and linguistic tasks \citep{hurst2024gpt,team2023gemini}. Despite this progress, LVLMs remain vulnerable to visual hallucination, producing fluent but visually unsupported content. Such errors may appear as non-existent objects, incorrect attributes, or unsupported relations, reducing the trustworthiness of LVLMs in settings where faithful visual grounding is required \citep{li2023evaluating,wang2023amber}. As LVLMs are increasingly considered for real-world decision-support and human-computer interaction, mitigating hallucination has become a central challenge for building reliable multimodal systems.

\begin{figure}[t]
    \centering
    \includegraphics[width=\columnwidth]{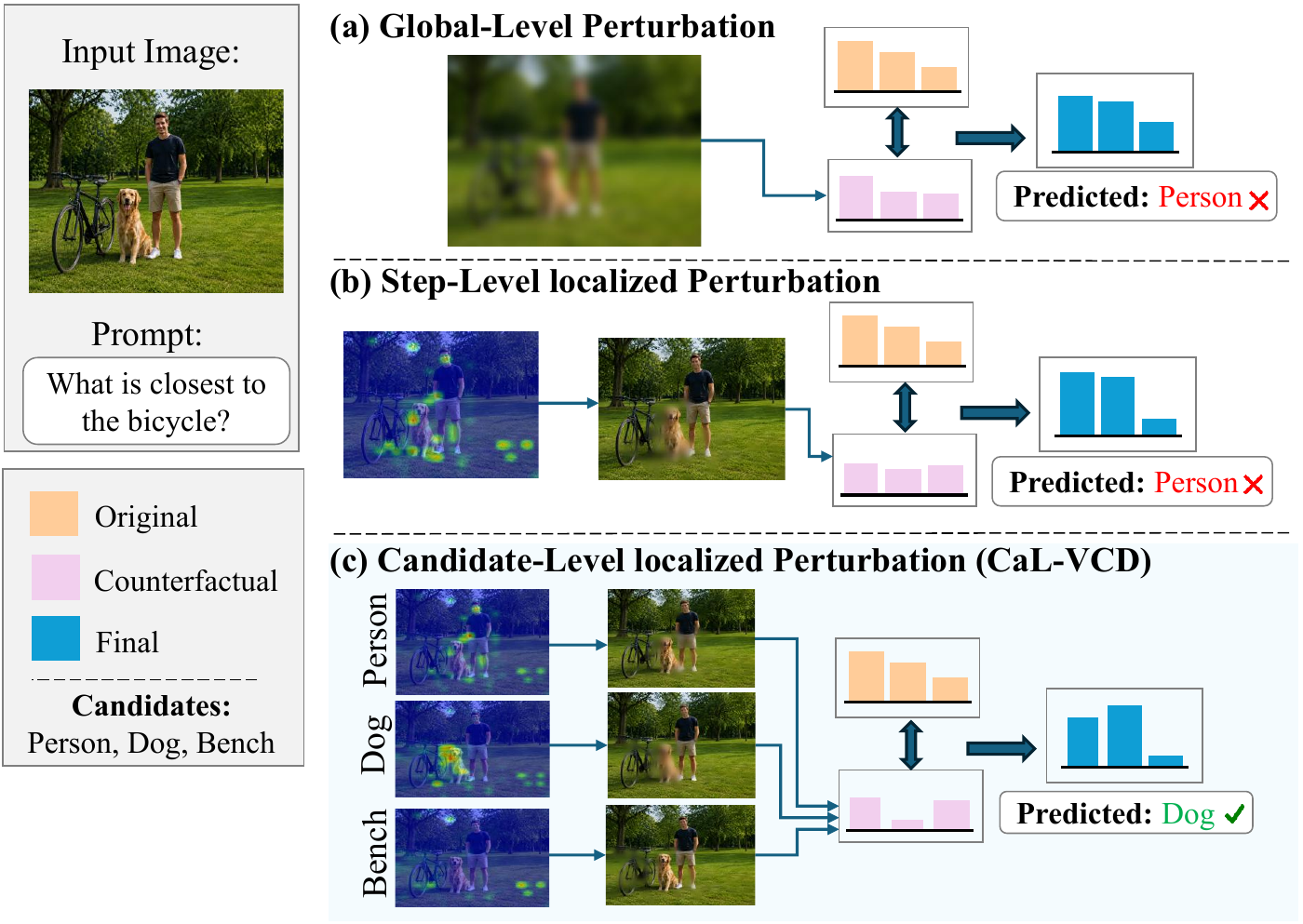}
    \caption{
    High-level comparison between global-level perturbation, step-level localization, and CaL-VCD. Unlike prior perturbation strategies that use a single counterfactual view, CaL-VCD constructs candidate-level localized counterfactuals and evaluates each candidate separately. This helps favor the visually supported candidate ``Dog'' over ``Person''. Bar plots are illustrative and ordered by the candidate list.
    }
    \label{fig:motivation}
\end{figure}

Hallucinations can arise from several interacting factors, including language-prior dominance, where frequent object co-occurrences can override weak visual evidence, as well as biased training data, insufficient visual grounding, and misaligned cross-modal attention \citep{li2023evaluating,zhou2024analyzing,xie2024v,li2026cross,kang2025see}. Existing mitigation methods span both training-based and inference-time strategies, with training-free approaches becoming increasingly attractive because they can be applied directly to frozen LVLMs without additional model updates. Among these, decoding-based approaches such as Visual Contrastive Decoding (VCD) intervene during generation by penalizing visually unsupported predictions \citep{huang2024opera,leng2024mitigating}. As conceptually illustrated in Figure~\ref{fig:motivation}(a), VCD constructs a single globally perturbed visual input that is reused throughout generation, and applies the resulting correction across all next-token candidates. While effective, such shared global interventions can alter visual information indiscriminately.
Recent contrastive methods have therefore moved beyond global-level perturbation toward step-conditioned interventions, in which the perturbation or correction can vary across decoding steps. As conceptually illustrated in Figure~\ref{fig:motivation}(b), step-level localization restricts the intervention at each step to selected visual regions rather than perturbing the entire image, with methods such as CHASD adopting this strategy \citep{huang2026chasd}. Although this improves the precision of the negative branch, a single decoding step may still contain several competitive next-token candidates, each potentially associated with different objects, attributes, or image regions. A step-level correction may therefore indicate that the model's prediction is sensitive to visual evidence, but it cannot determine how each candidate responds to its own candidate-relevant region.

\begin{figure}[t]
    \centering
    \includegraphics[width=0.9\columnwidth]{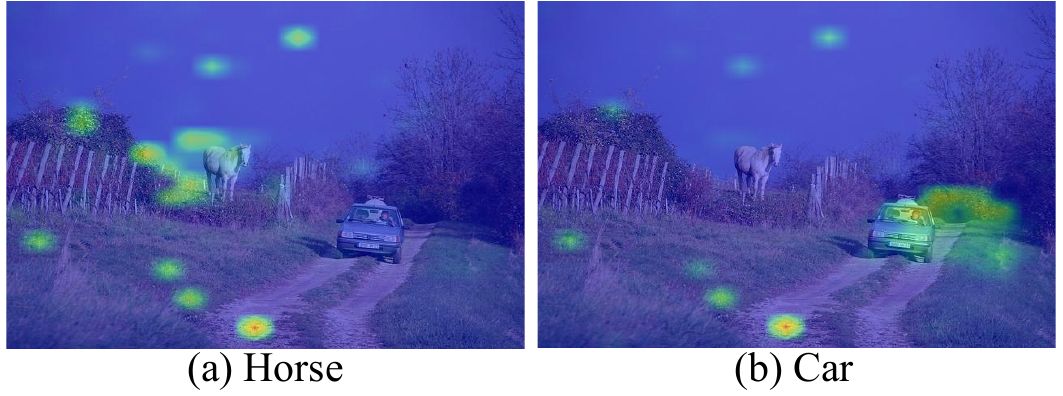}
    \caption{
    Candidate-level localization for competing candidates. For the prompt ``What object is on the left, the car or the horse?'', the candidates ``horse'' and ``car'' attend to different regions, while existing methods consider them jointly.
    }
    \label{fig:candidate_masks}
\end{figure}

Our candidate-conditioned analysis makes this limitation explicit. For a fixed image, prefix, and decoding step, we separately extract a visual mask for each competitive next-token candidate. As illustrated in Figure~\ref{fig:candidate_masks}, the competing candidates ``horse'' and ``car'' localize to different, semantically corresponding visual regions. 
Competing candidates within a single decoding step can therefore exhibit different localization patterns. This observation motivates moving visual contrastive decoding from the step level to the candidate level decoding, where each competing candidate is evaluated against its own localized counterfactual rather than one shared perturbation for the entire step.

Building on this observation,  we propose \textbf{CaL-VCD}: \textbf{C}andidate-\textbf{a}ware \textbf{L}ocalized \textbf{V}isual \textbf{C}ontrastive \textbf{D}ecoding, a training-free framework for hallucination mitigation in LVLMs. Its central departure from prior contrastive decoding is to define the localized perturbation and correction at the candidate level rather than sharing one correction across the complete next-token distribution, as shown in Figure~\ref{fig:motivation}(c). CaL-VCD identifies competitive next-token candidates and measures their layer-wise probability variation, which serves as a candidate-specific hesitation signal. Candidates selected by this signal undergo localized calibration, where CaL-VCD extracts a candidate-conditioned visual region, constructs a localized counterfactual, and updates only the corresponding candidate logit according to its localized visual sensitivity. An independent visual-null persistence branch additionally suppresses high-confidence candidates whose probabilities persist when the image is replaced by a visual-null input.

Our contributions are: (1) a candidate-level analysis showing that competing next-token candidates can exhibit distinct localization patterns, together with the identification of layer-wise probability variation and visual-null persistence as complementary signals for selective intervention; (2) hesitation-gated candidate-aware contrastive decoding that constructs a separate candidate-conditioned localized counterfactual and correction for each hesitant candidate; (3) an independent selective visual-null persistence gate for high-confidence candidates with strong visual-null retention; and (4) evaluation across multiple LVLMs on hallucination benchmarks CHAIR \citep{rohrbach2018object}, POPE \citep{li2023evaluating}, AMBER \citep{wang2023amber}, MME \citep{fu2025mme}, and MMHal-Bench \citep{sun2024aligning}, showing improved hallucination mitigation over strong training-free baselines while preserving generation quality.

\begin{figure*}[!t]
    \centering
    \includegraphics[width=\textwidth]{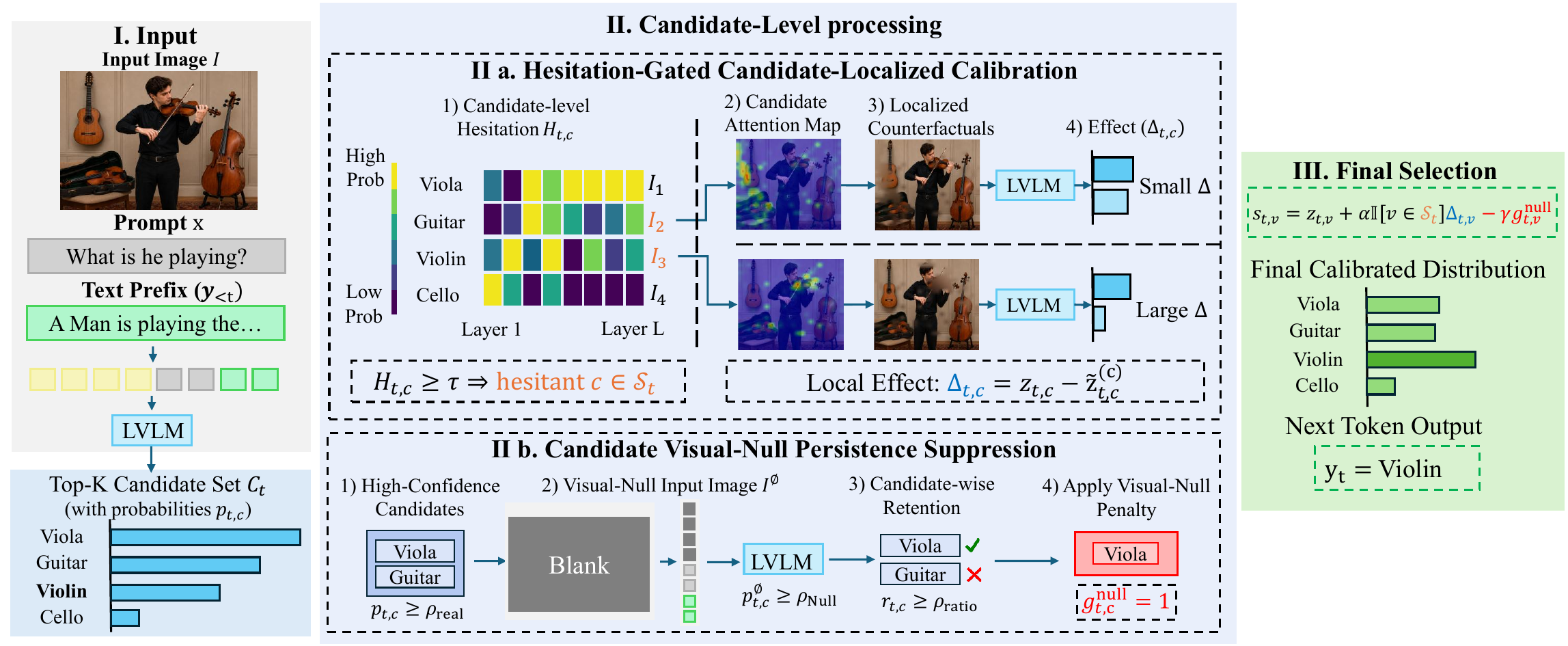}
\caption{Overview of CaL-VCD at decoding step $t$. I. The frozen LVLM produces the top-$K$ candidate set $\mathcal{C}_t$. IIa. Candidate-level hesitation selects high hesitant candidates ``guitar'' and ``violin'' for localized counterfactual calibration, producing candidate-specific localized contrastive effects $\Delta_{t,c}$. IIb. In parallel, the candidate ``viola'' exhibits a high retention with a visual-null input and satisfies all the visual-null gate criteria, activating $g_{t,c}^{\mathrm{null}}$ and receiving a penalty. III. The original logits, localized contrastive effects, and visual-null penalty, are combined into final scores $s_t$, selecting the visually supported next token $y_t=\text{``violin.''}$}
    \label{fig:cal_vcd_overview}
\end{figure*}

\section{Related Work}
\paragraph{Mitigating Hallucinations.} Visual hallucination in LVLMs refers to generated content that conflicts with, or is unsupported by, the image, often appearing as object, attribute, or relation errors \citep{wang2023amber}. Across these types, it is commonly evaluated using hallucination-specific benchmarks such as CHAIR, POPE, MMHal-Bench, MME, and AMBER, supporting both discriminative and generative tasks \citep{rohrbach2018object,li2023evaluating,sun2024aligning,fu2025mme,wang2023amber}. Existing mitigation work includes training-based alignment, such as LRV-Instruction and V-DPO, which improve grounding through hallucination-aware instruction data or vision-guided preference optimization, but require additional data or parameter updates \citep{liu2024mitigating,xie2024v}. This has motivated training-free methods that can be applied to frozen LVLMs at inference time. Post-hoc approaches such as LURE revise generated descriptions using co-occurrence, uncertainty, and object position, while decoding-based methods intervene during generation itself \citep{zhou2024analyzing}. OPERA penalizes over-trust patterns in self-attention, while ICD contrasts standard and instruction-disturbed decoding to suppress hallucinated concepts \citep{huang2024opera,wang2024mitigating}. M3ID and PAI contrast image-conditioned predictions with image-free or pure-text references to strengthen visual dependence and reduce text-driven predictions \citep{favero2024multi,liu2024paying}. CaL-VCD extends this training-free decoding paradigm to candidate-level intervention.

\paragraph{Selective Intervention.} Selective correction avoids treating every generated token as equally hallucination-prone \citep{xi2026cluetracer}. OPERA uses self-attention aggregation patterns to penalize over-trusted candidates and can roll back generation when such patterns persist \citep{huang2024opera}. HALC restricts costly focal-contrast processing to object-related tokens using syntactic cues \citep{chen2024halc}, while SAVER uses visual attention patterns and early-layer visual feedback for selective revision \citep{li2026saver}. HTDC uses layer-wise hesitation to activate calibration only at unstable decoding steps, limiting interference with stable predictions \citep{liu2026htdc}. 
Although selective intervention can reduce unnecessary computation and overcorrection, existing methods typically make one intervention decision per step and apply the correction across the candidate distribution. CaL-VCD instead measures hesitation separately for each candidate and routes only selected candidates to localized calibration.

\paragraph{Localized Contrastive Decoding.} Building on VCD's global image-level contrast \citep{leng2024mitigating}, recent work has introduced more fine-grained interventions. AVISC identifies over-attended ``blind tokens'' and recalibrates next-token probabilities by contrasting predictions with and without them \citep{woo2025don}. CMAC shifts contrastive distortion from the image level to the attention level by masking value vectors associated with strong cross-modal attention \citep{li2026cross}. ACG performs contrastive guidance within self-attention by comparing vision-language and language-only attention paths \citep{jo2026attention}. SID uses context- and text-aware visual token selection to induce more informative hallucinated distributions \citep{huo2024self}, while CHASD applies attention-guided localized perturbation only at uncertain decoding steps \citep{huang2026chasd}. Nevertheless, existing localized methods often focus on where to apply contrastive correction, whereas CaL-VCD constructs a distinct localized counterfactual for each selected candidate, allowing competing candidates to be assessed against their own relevant visual evidence.

\section{Methodology}

\subsection{Overview}
We propose \textbf{CaL-VCD}, a training-free decoding method applicable across compatible white-box LVLMs that evaluates visual sensitivity separately for competing next-token candidates, as shown in Figure \ref{fig:cal_vcd_overview}. At each generation step, per-candidate layer-wise probability variation selects candidates for candidate-conditioned localized calibration, while an independent visual-null branch suppresses high-confidence candidates that remain probable without image-specific evidence. Both branches modify only selected candidate logits, leaving the underlying LVLM frozen.

\subsection{Preliminaries} 
\paragraph{Autoregressive LVLM Decoding.}
Let $I$ denote the input image and $x$ the text prompt. At decoding step $t$, the LVLM predicts the next token from the distribution
\[
p_t=p_\theta(\cdot \mid I,x,y_{<t})
=
\operatorname{softmax}(z_t),
\]
where $z_t$ denotes the next-token logits and $y_{<t}$ is the generated prefix. Greedy decoding selects the index of largest probability $\arg\max_y p_\theta(y \mid I, x, y_{<t})$.

\paragraph{Visual Contrastive Decoding.}
Visual contrastive decoding (VCD) compares next-token predictions under the original image $I$ and a perturbed image $\tilde{I}$~\cite{leng2024mitigating}. Given original logits $z_t$ and perturbed-image logits $\tilde{z}_t$, the calibrated logits can be written as
\[
s_t = (1+\alpha)z_t - \alpha \tilde{z}_t,
\]
where $\alpha$ controls the strength of the contrastive correction.

\subsection{Hesitation-Gated Candidate-Localized Calibration}
\label{sec:localized_calibration}

\begin{figure}[t]
    \centering
    \includegraphics[width=\columnwidth]{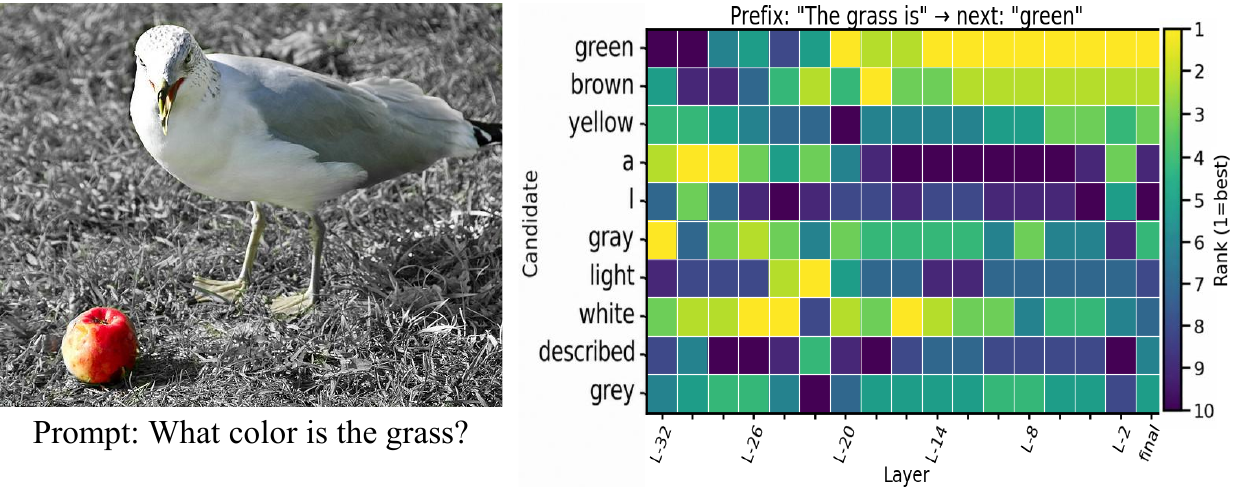}
    \caption{
Qualitative example of hallucinated attribute prediction. Given the prefix ``The grass is'', the model selects green, despite the visible grass being gray/white. The heatmap shows layer-wise candidate ranks; lower is better.
}
    \label{fig:grass-instability}
\end{figure}

\paragraph{Competitive Candidate Behavior.}
We conducted a layer-wise candidate-level prediction analysis to examine the behavior of competing candidates. As shown in Figure~\ref{fig:grass-instability}, given the prefix ``The grass is'', the model ultimately selects an incorrect candidate ``green'' in the end, although the correct candidates ``gray'' and ``white'' remain competitive alternatives across layers. Deeper layers likely favor candidates that better match linguistic regularities or dataset priors. Such variation in candidate predictions across layers suggests that the final-layer prediction alone may overlook competitive candidates that warrant further visual evaluation. We refer to this unstable pattern among competitive candidates as \emph{``candidate-level hesitation'}'. Different from previous studies that only use the prefix \citep{li2025hidden,fazli2026context}, we analyze the predictions at a finer granularity containing both the prefix and the potential candidates.

\paragraph{Candidate-level Hesitation.} 
In order to identify candidates for further evaluation, we introduce candidate-level hesitation.
At decoding step $t$, let $p_t=\operatorname{softmax}(z_t)$ denote the next-token distribution. We first form the initial candidate set $\mathcal{C}_t$ by selecting the top-$K$ candidates as
\begin{equation} \mathcal{C}_t = \mathcal{F}\!\left( \operatorname{TopK}(p_t,K) \right), \label{eq:candidate_set} 
\end{equation} 
where $K$ is the initial candidate-set size and $\mathcal{F}$ excludes candidates unsuitable for visual calibration, such as punctuation and function tokens. Excluded candidates are not replaced.

Then, we compute candidate-level hesitation
by considering the variances of probabilities across layers. 
We map selected intermediate decoder states to vocabulary logits using the model's language-model head. Let $q_{t,c}^{(\ell)}$ denote the probability assigned to candidate $c\in\mathcal{C}_t$ at the decoder layer-$\ell$ after applying softmax. We define candidate-level hesitation $H_{t,c}$ using variances as
\begin{equation}
H_{t,c}
=
\operatorname{Var}_{\ell\in\mathcal{L}_h}
q_{t,c}^{(\ell)},\\
\end{equation}
where $\mathcal{L}_h$ includes the selected intermediate layers and the final layer.
The hesitant candidate set $\mathcal{S}_t$ 
can be obtained as 
\begin{equation}
\mathcal{S}_t
=
\left\{
c\in\mathcal{C}_t
\mid
H_{t,c}\geq\tau_h
\right\},
\label{eq:candidate_hesitation}
\end{equation}
where $\tau_h$ is the hesitation gate threshold. 

\paragraph{Candidate-aware Localized Contrastive Decoding.}
For each hesitant candidate $c\in\mathcal{S}_t$, we temporarily append $c$ to the current prefix and perform a candidate-conditioned forward pass to extract attention from the appended candidate position to the visual tokens. 
We aggregate the candidate-to-visual-token attention over selected decoder layers $\mathcal{L}_a$. The highest-attention visual patches define a candidate-specific region, which is projected to image space to obtain a soft mask $M_t^{(c)}$.
Using this mask, we construct a candidate-conditioned localized counterfactual $\widetilde{I}_t^{(c)}$:
\begin{equation}
\widetilde{I}_t^{(c)}
=
\left(1-M_t^{(c)}\right)\odot I
+
M_t^{(c)}\odot\mathcal{B}_{\sigma}(I),\\
\end{equation}
where $\mathcal{B}_{\sigma}$ denotes Gaussian blur with scale $\sigma$.
Using the candidate-conditioned localized counterfactual $\widetilde{I}_t^{(c)}$, 
we compute candidate $c$'s counterfactual logit under the original prefix and measure its localized contrastive effect $\Delta_{t,c}$ as
\begin{equation}
\Delta_{t,c}
=
z_{t,c}
-
\widetilde{z}_{t,c}^{(c)}.
\label{eq:local_counterfactual}
\end{equation}
A positive candidate-specific effect $\Delta_{t,c}$ indicates that the candidate is sensitive to its localized region, and a negative value indicates the opposite. 

Unlike standard VCD, which uses one perturbed image for the complete next-token distribution, our CaL-VCD constructs a separate localized counterfactual for each hesitant candidate, and the resulting contrastive effect is applied only to the candidate used to construct the counterfactual.

\begin{table*}[t]
\centering
\begingroup
\small
\setlength{\tabcolsep}{0.8mm}
\begin{tabular}{@{}lcccccccccccccccccc@{}}
\toprule
\multirow{3}{*}{Method}
& \multicolumn{6}{c}{LLaVA-1.5-7B}
& \multicolumn{6}{c}{InstructBLIP}
& \multicolumn{6}{c}{MiniGPT-4} \\
\cmidrule(lr){2-7} \cmidrule(lr){8-13} \cmidrule(l){14-19}
& \multicolumn{2}{c}{Rand.}
& \multicolumn{2}{c}{Pop.}
& \multicolumn{2}{c}{Adv.}
& \multicolumn{2}{c}{Rand.}
& \multicolumn{2}{c}{Pop.}
& \multicolumn{2}{c}{Adv.}
& \multicolumn{2}{c}{Rand.}
& \multicolumn{2}{c}{Pop.}
& \multicolumn{2}{c}{Adv.} \\
\cmidrule(lr){2-3} \cmidrule(lr){4-5} \cmidrule(lr){6-7}
\cmidrule(lr){8-9} \cmidrule(lr){10-11} \cmidrule(lr){12-13}
\cmidrule(lr){14-15} \cmidrule(lr){16-17} \cmidrule(l){18-19}
& Acc. & F1 & Acc. & F1 & Acc. & F1
& Acc. & F1 & Acc. & F1 & Acc. & F1
& Acc. & F1 & Acc. & F1 & Acc. & F1 \\
\midrule
Greedy
& 86.80 & 85.70 & 85.83 & 84.40 & 76.13 & 75.97
& 83.81 & 84.59 & 77.90 & 79.20 & 76.10 & 76.61
& 61.07 & 56.41 & 58.10 & 55.63 & 56.23 & 54.49 \\
VCD
& 84.91 & 85.73 & 83.13 & 83.09 & 77.50 & 79.65
& 84.74 & 85.06 & 77.77 & 79.18 & 76.40 & 78.35
& 61.31 & 62.32 & 59.77 & 61.65 & 58.33 & 60.79 \\
OPERA
& \underline{88.69} & 88.34 & \underline{86.13} & 85.69 & 82.00 & 82.19
& 89.11 & 88.61 & 83.00 & 82.71 & 81.57 & 81.85
& \underline{65.40} & \underline{63.32} & 60.57 & 60.81
& 61.87 & \underline{62.40} \\
DoLa
& 88.35 & 88.56 & 86.03 & \underline{86.39} & 79.27 & 81.05
& 89.73 & \underline{89.74} & 82.17 & 83.01 & 79.40 & 80.88
& 60.24 & 55.55 & 57.50 & 55.34 & 56.43 & 55.71 \\
HALC
& 87.66 & 87.39 & 84.20 & 85.39 & 80.17 & 81.89
& 89.21 & 89.21 & 82.07 & 82.83 & 78.07 & 79.69
& 58.01 & 53.71 & 56.97 & 52.93 & 55.87 & 54.97 \\
AGLA
& 86.87 & 85.75 & 85.80 & 84.36 & \underline{82.57} & \underline{82.69}
& 87.46 & 86.93 & 83.07 & 81.46 & \textbf{82.27} & 82.06
& -- & -- & -- & -- & -- & -- \\
PAI
& 88.35 & 88.56 & 84.57 & 85.27 & 81.57 & 82.67
& -- & -- & -- & -- & -- & --
& 61.55 & 63.01 & 64.10 & 63.10 & 58.97 & 60.66 \\
VISTA
& \textbf{88.76} & \underline{89.25} & 84.93 & 85.72 & 77.77 & 80.27
& \underline{90.03} & \textbf{89.83} & \textbf{83.57} & \textbf{84.28}
& 81.63 & \underline{82.33}
& 64.50 & 63.17 & \textbf{65.93} & \textbf{63.63}
& \underline{62.17} & 62.03 \\
\rowcolor{gray!10}
\textbf{CaL-VCD}
& \textbf{88.76} & \textbf{89.37} & \textbf{87.00} & \textbf{86.44}
& \textbf{83.60} & \textbf{83.47}
& \textbf{90.10} & \textbf{89.83} & \underline{83.23} & \underline{83.60}
& \underline{81.67} & \textbf{82.61}
& \textbf{66.74} & \textbf{63.88} & \underline{65.53} & \underline{63.51}
& \textbf{62.63} & \textbf{62.55} \\
\bottomrule
\end{tabular}
\endgroup
\caption{Results on the POPE benchmark. Accuracy and F1 are reported for the
Random (Rand.), Popular (Pop.), and Adversarial (Adv.) splits. Best values are
bolded; second-best are underlined.}
\label{tab:pope_results}
\end{table*}

\begin{table}[t]
\centering
\begingroup
\small
\setlength{\tabcolsep}{1mm}
\begin{tabular}{@{}lcccccc@{}}
\toprule
\multirow{2}{*}{Method}
& \multicolumn{2}{c}{LLaVA-1.5-7B}
& \multicolumn{2}{c}{InstructBLIP}
& \multicolumn{2}{c}{MiniGPT-4} \\
\cmidrule(lr){2-3}
\cmidrule(lr){4-5}
\cmidrule(l){6-7}
& $\mathrm{C}_s\downarrow$
& $\mathrm{C}_i\downarrow$
& $\mathrm{C}_s\downarrow$
& $\mathrm{C}_i\downarrow$
& $\mathrm{C}_s\downarrow$
& $\mathrm{C}_i\downarrow$ \\
\midrule
Greedy & 53.80 & 15.29 & 59.00 & 24.01 & 33.60 & 9.55 \\
VCD    & 52.80 & 15.21 & 62.40 & 19.68 & 33.20 & 10.82 \\
OPERA  & 46.20 & 14.30 & 48.40 & 14.51 & 29.40 & 10.19 \\
DoLa   & 49.20 & \textbf{13.45} & 62.20 & 19.72 & 31.00 & 9.54 \\
HALC   & 46.20 & 14.19 & 43.60 & 11.97 & 31.00 & 9.55 \\
AGLA   & 53.00 & \underline{13.51} & 48.60 & 13.61 & -- & -- \\
PAI    & 46.00 & 13.88 & -- & -- & 30.80 & 9.28 \\
VISTA  & \underline{45.20} & 13.88 & \underline{39.20} & \underline{10.81}
       & \underline{29.20} & \underline{8.25} \\
\rowcolor{gray!10}
\textbf{CaL-VCD}
       & \textbf{43.20} & 13.84 & \textbf{36.00} & \textbf{10.31}
       & \textbf{28.80} & \textbf{8.17} \\
\bottomrule
\end{tabular}
\endgroup
\caption{
Results on CHAIR for long-form generation using the 500-image MS-COCO
subset~\citep{lin2014microsoft}. $\mathrm{C}_s$ and $\mathrm{C}_i$ denote sentence- and instance-level hallucination rates.
}
\label{tab:chair_results}
\end{table}

\subsection{Candidate Visual-null Persistence Suppression}
\paragraph{Candidate Visual-Null Retention.}

Although higher candidate-level hesitation can identify certain competitive candidates for further evaluation, low hesitation does not necessarily indicate that a
candidate is reliable. 
A candidate may instead be consistently likely due to co-occurrence biases and unimodal priors~\citep{li2023evaluating,leng2024mitigating,favero2024multi}. 
This motivates designing a complementary branch that magnifies language effects to disclose these language-driven hallucinated candidates.
To do this, we replace the image with a uniform gray (visual-null) input to remove image-specific content while preserving the prompt and generated prefix. 
Empirically, we observe that if a candidate retains a large fraction of its original-image probability under the visual-null input, it may be strongly influenced by such priors and therefore potentially hallucinated.

\paragraph{Visual-Null Persistence Suppression.}
To reduce the probabilities of potentially incorrect candidates that remain likely without image-specific evidence, we introduce a candidate visual-null persistence suppression branch.
To measure how strongly a candidate's probability persists without
image-specific content, we define visual-null retention.
Given the same prompt and decoding prefix under a visual-null input $I^{\varnothing}$, such as a blank image, the model produces the probability distribution $p_t^{\varnothing}$. The visual-null retention of each candidate $c\in\mathcal{C}_t$ is defined as
\begin{equation}
    r_{t,c}=p_{t,c}^{\varnothing}/\max(p_{t,c},\epsilon),
\end{equation}
where $p_{t,c}$ is the probability of candidate $c$ under the original image 
and $\epsilon$ ensures numerical stability.

If the candidate probability under the original image exceeds the threshold $p_{t,c}\geq\rho_{\mathrm{real}}$, the visual-null probability exceeds the threshold $p_{t,c}^{\varnothing}\geq\rho_{\mathrm{null}}$, and its retention exceeds the threshold $r_{t,c}\geq\rho_{\mathrm{ratio}}$, then we consider it to be a candidate potentially suitable for suppression. Visual-null retention is the main persistence signal, while the probability thresholds focus suppression only on high-probability candidates. In addition, visual-null suppression is considered only for candidates in $\mathcal{C}_t\cap\mathcal{V}_{\mathrm{vis}}$, where $\mathcal{V}_{\mathrm{vis}}$ denotes a fixed vocabulary of visual objects, attributes, and relations. Therefore, the visual-null gate $g_{t,c}^{\mathrm{null}}\in\{0,1\}$ can be defined as
\begin{equation}
\begin{aligned}
g_{t,c}^{\mathrm{null}}
=
\mathbb{I}\!\big[
&c\in\mathcal{C}_t
\land c\in\mathcal{V}_{\mathrm{vis}}
\land p_{t,c}\geq\rho_{\mathrm{real}}\\
&\land p_{t,c}^{\varnothing}\geq\rho_{\mathrm{null}}
\land r_{t,c}\geq\rho_{\mathrm{ratio}}
\big].
\end{aligned}
\label{eq:null_gate}
\end{equation}

\subsection{Final Decoding Score}
The localized contrastive and visual-null branches are evaluated independently, such that a
token may receive either, both, or neither adjustment. The final decoding score
for each token in the entire vocabulary $v\in\mathcal{V}$ is:
\begin{equation}
s_{t,v}
=
z_{t,v}
+
\mathbb{I}[v\in\mathcal{S}_t]\,
\alpha\Delta_{t,v}
-
\gamma g_{t,v}^{\mathrm{null}}.
\label{eq:final_score}
\end{equation}
where $\alpha$ and $\gamma$ control localized calibration and visual-null suppression, respectively. 
Tokens selected by neither branch retain their original logits unchanged, and the next token is selected from the full vocabulary at each step.

\begin{table*}[t]
\centering
\begingroup
\small
\setlength{\tabcolsep}{0.25mm}
\begin{tabular}{@{}lccccccccccccccccccccc@{}}
\toprule
\multirow{2}{*}{Method}
& \multicolumn{7}{c}{LLaVA-1.5-7B}
& \multicolumn{7}{c}{InstructBLIP}
& \multicolumn{7}{c}{MiniGPT-4} \\
\cmidrule(lr){2-8}
\cmidrule(lr){9-15}
\cmidrule(l){16-22}
& $\mathrm{C}_i\downarrow$
& Cov.$\uparrow$
& Hal.$\downarrow$
& Cog.$\downarrow$
& Acc.$\uparrow$
& F1$\uparrow$
& \textbf{Score}$\uparrow$
& $\mathrm{C}_i\downarrow$
& Cov.$\uparrow$
& Hal.$\downarrow$
& Cog.$\downarrow$
& Acc.$\uparrow$
& F1$\uparrow$
& \textbf{Score}$\uparrow$
& $\mathrm{C}_i\downarrow$
& Cov.$\uparrow$
& Hal.$\downarrow$
& Cog.$\downarrow$
& Acc.$\uparrow$
& F1$\uparrow$
& \textbf{Score}$\uparrow$ \\
\midrule
Greedy
& 8.1 & 48.5 & 27.8 & 2.8 & 71.4 & 74.3 & 83.1
& 18.2 & 53.2 & 57.2 & 6.4 & 75.9 & 81.4 & 81.6
& 16.5 & 62.1 & 65.2 & 11.1 & 60.1 & 61.7 & 72.6 \\

VCD
& 7.2 & \underline{51.1} & 32.9 & 3.4 & 70.5 & 73.6 & 83.2
& 13.2 & 53.8 & 51.1 & 6.5 & 69.5 & 75.6 & 81.2
& 15.7 & 61.2 & 63.9 & 9.3 & 56.5 & 59.3 & 71.8 \\

OPERA
& 6.6 & 49.5 & 29.3 & 3.2 & 75.9 & 79.9 & 86.65
& \underline{7.9} & 51.8 & \textbf{32.2} & 3.6
& \underline{77.1} & \underline{82.4} & \underline{87.25}
& 13.7 & 56.4 & \textbf{55.9} & \underline{6.7}
& 64.6 & 67.9 & 77.1 \\

DoLa
& 6.1 & 50.8 & 27.7 & 2.9 & 74.8 & 77.8 & 85.85
& 14.2 & \textbf{55.4} & 56.6 & 7.0 & 74.3 & 80.6 & 83.2
& 16.1 & \underline{62.9} & 66.7 & 11.6 & 59.4 & 69.9 & 76.9 \\

HALC
& 6.0 & 49.3 & 27.8 & 2.6 & 74.6 & 77.5 & 85.75
& 12.9 & 53.3 & 55.3 & 5.4 & 74.3 & 80.6 & 83.85
& 15.5 & 53.2 & 77.8 & 15.6 & 61.2 & \underline{70.8} & 77.65 \\

AGLA
& 7.2 & \underline{51.1} & 33.0 & 3.8
& \textbf{79.8} & \underline{81.8} & \underline{87.3}
& 8.0 & 53.3 & \underline{32.5} & 4.2 & 75.7 & 79.6 & 85.8
& -- & -- & -- & -- & -- & -- & -- \\

PAI
& 5.9 & 50.1 & \textbf{23.8} & \underline{2.1}
& 77.1 & 77.1 & 85.6
& -- & -- & -- & -- & -- & -- & --
& 13.3 & 58.7 & \underline{59.9} & 10.1
& \underline{67.7} & 69.1 & \underline{77.9} \\

VISTA
& \textbf{5.5} & 50.0 & \underline{24.6} & \textbf{2.0}
& 72.4 & 74.7 & 84.6
& \textbf{7.2} & 49.4 & 37.9 & \textbf{2.9}
& 76.0 & 80.6 & 86.7
& \textbf{10.7} & 55.0 & 61.7 & \textbf{6.4}
& 63.7 & 64.8 & 77.05 \\

\rowcolor{gray!10}
\textbf{CaL-VCD}
& \underline{5.8} & \textbf{51.7} & 26.1 & 2.5
& \underline{78.7} & \textbf{83.9} & \textbf{89.05}
& \textbf{7.2} & \underline{55.1} & 39.1 & \underline{3.4}
& \textbf{78.7} & \textbf{83.5} & \textbf{88.15}
& \underline{13.2} & \textbf{63} & 64.6 & 9.9
& \textbf{69.1} & \textbf{71.3} & \textbf{79.05} \\
\bottomrule
\end{tabular}
\endgroup
\caption{
Results on AMBER across three LVLM backbones. Generative benchmark metrics are
instance-level CHAIR ($\mathrm{C}_i$), coverage (Cov.), hallucination rate
(Hal.), and cognition error (Cog.); discriminative benchmark metrics are
accuracy and F1. Score denotes the overall AMBER score.
}
\label{tab:amber_results}
\end{table*}

\begin{table}[t]
\centering
\begingroup
\small
\setlength{\tabcolsep}{0.8mm}
\begin{tabular}{@{}lccccc@{}}
\toprule
\multirow{2}{*}{Method}
& \multicolumn{2}{c}{Object-level}
& \multicolumn{2}{c}{Attribute-level}
& \multirow{2}{*}{\textbf{Total} $\uparrow$} \\
\cmidrule(lr){2-3}
\cmidrule(lr){4-5}
& Existence $\uparrow$ & Count $\uparrow$ & Position $\uparrow$
& Color $\uparrow$ & \\
\midrule
Greedy & 185.0 & 128.3 & 128.3 & 170.0 & 611.6 \\
VCD    & 190.0 & 138.3 & 108.3 & 163.3 & 599.9 \\
OPERA  & 190.0 & 143.3 & 133.3 & 170.0 & 636.6 \\
DoLa   & 190.0 & 143.3 & 128.3 & 170.0 & 631.6 \\
HALC   & 190.0 & 143.3 & 133.3 & 170.0 & 636.6 \\
AGLA   & 195.0 & 146.6 & 133.3 & 170.0 & \underline{644.9} \\
PAI    & 190.0 & 146.6 & 133.3 & 175.0 & \underline{644.9} \\
VISTA  & 195.0 & 148.3 & 116.6 & 160.0 & 619.9 \\
\rowcolor{gray!10}
\textbf{CaL-VCD}
       & 190.0 & 158.3 & 133.3 & 170.0 & \textbf{651.6} \\
\bottomrule
\end{tabular}
\endgroup
\caption{
Results on the hallucination-related MME perception subsets using
LLaVA-1.5-7B. We report object existence, counting, position, color, and their
total score.
}
\label{tab:mme_results}
\end{table}

\begin{table}[t]
\centering
\begingroup
\small
\setlength{\tabcolsep}{1mm}
\begin{tabular}{@{}lcccccc@{}}
\toprule
\multirow{2}{*}{Method}
& \multicolumn{2}{c}{LLaVA-1.5-7B}
& \multicolumn{2}{c}{InstructBLIP}
& \multicolumn{2}{c}{MiniGPT-4} \\
\cmidrule(lr){2-3} \cmidrule(lr){4-5} \cmidrule(l){6-7}
& Score$\uparrow$ & Hal.$\downarrow$
& Score$\uparrow$ & Hal.$\downarrow$
& Score$\uparrow$ & Hal.$\downarrow$ \\
\midrule
Greedy & 2.34 & 0.6 & 2.18 & 0.58 & 1.86 & 0.67 \\
VCD    & 2.19 & 0.6 & 2.02 & 0.64 & 1.78 & 0.68 \\
OPERA  & 2.38 & 0.55 & \underline{2.42} & \underline{0.52}
       & 1.88 & 0.67 \\
DoLa   & 2.42 & 0.57 & 2.18 & 0.55 & 1.82 & 0.66 \\
HALC   & 2.42 & 0.58 & 2.08 & 0.58 & 1.86 & 0.66 \\
AGLA   & 2.38 & 0.57 & 2.34 & 0.55 & -- & -- \\
PAI    & 2.2 & \textbf{0.44} & -- & -- & \underline{2.01} & \textbf{0.58} \\
VISTA  & \underline{2.5} & 0.54 & 2.18 & 0.59 & 1.98 & 0.62 \\
\rowcolor{gray!10}
\textbf{CaL-VCD}
       & \textbf{2.52} & \underline{0.52}
       & \textbf{2.59} & \textbf{0.50}
       & \textbf{2.09} & \underline{0.59} \\
\bottomrule
\end{tabular}
\endgroup
\caption{Results on MMHal-Bench. Score measures response quality, while HalRate (Hal.) denotes the hallucination rate. Metrics are computed using GPT-5.4-mini as the LLM judge.}
\label{tab:mmhal_results}
\end{table}

\section{Experiments}
\subsection{Implementation Details}
\paragraph{Settings.} 
We evaluate CaL-VCD on LVLMs LLaVA-1.5 \citep{liu2023visual}, InstructBLIP \citep{dai2023instructblip}, and MiniGPT-4 \citep{zhu2024minigpt}, as they are widely used in prior hallucination-mitigation studies, permitting controlled comparison with established decoding baselines. Unless otherwise stated, we use $K=10$ and compute candidate-level variance over decoder layers $\mathcal{L}_h=\{-8,-6,-4,-2\}$ and the final layer, with $\tau_h=0.04$. Candidate-conditioned attention is averaged across multiple decoder layers $\mathcal{L}_a=\{-20,-16,-12,-8,-4\}$ and all heads.
We retain the top $15\%$ of visual patches by attention, smooth the upsampled mask, and apply perturbation Gaussian blur with radius $4$ to construct the localized counterfactual. Candidate logits are updated using Eq.~\ref{eq:final_score} with $\alpha=1$. For the visual-null branch, we use $\rho_{\mathrm{real}}=0.25$, $\rho_{\mathrm{null}}=0.05$, $\rho_{\mathrm{ratio}}=0.25$, and $\gamma=0.5$, with a uniform gray visual-null input $I^{\varnothing}$, and eligible tokens being restricted to $\mathcal{V}_{\mathrm{vis}}$, comprising object, attribute, and relation vocabularies derived from COCO and Visual Genome \citep{lin2014microsoft,krishna2017visual}.

\paragraph{Baselines.}
We compare CaL-VCD with greedy decoding and established training-free hallucination-mitigation methods, including VCD \citep{leng2024mitigating},
OPERA \citep{huang2024opera}, DoLa \citep{chuang2024dola}, HALC \citep{chen2024halc}, AGLA \citep{an2025mitigating}, PAI \citep{liu2024paying}, and VISTA \citep{li2025hidden}. Across all results, ``--'' indicates that the official implementation does
not support the corresponding LVLM backbone.

\subsection{Results and Discussion} 
\begin{figure}[t]
    \centering
    \includegraphics[width=0.8\columnwidth]{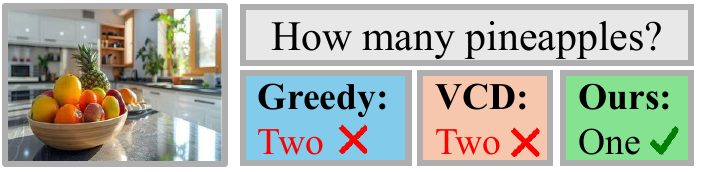}
\caption{
Illustrative counting example. Greedy and VCD overcount the pineapple; CaL-VCD answers correctly.
}
    \label{fig:qualitative}
\end{figure}

\paragraph{Benchmark Results.} Tables~\ref{tab:pope_results}--\ref{tab:mmhal_results} compare CaL-VCD with greedy decoding and representative inference-time hallucination-mitigation methods across five benchmarks and three LVLM backbones. Across these benchmarks, the results show consistent improvements across binary question answering, fine-grained perception, and long-form generation. In addition, the results with different backbones show strong generalization of our method.
Figure~\ref{fig:qualitative} qualitatively compares CaL-VCD with greedy decoding and VCD; further examples appear in the Supplementary Material.

Averaged over the three splits and backbones, the POPE results in Table~\ref{tab:pope_results} show CaL-VCD improves accuracy and F1 by 5.3 and 5.8 points over greedy decoding, with its largest improvement on the adversarial split. Importantly, the concurrent accuracy and F1 improvements suggest that the method does not reduce hallucination simply by shifting predictions toward a single response class. Relative to the strongest complete baseline, VISTA, CaL-VCD obtains gains of 1.1 accuracy points and 0.5 F1 points on average across the three splits and backbones.

The CHAIR results (Table~\ref{tab:chair_results}) provide complementary evaluation under long-form generation. Averaged over three backbones, CaL-VCD reduces $\mathrm{C}_s$ and $\mathrm{C}_i$ by 12.8 and 5.5 points relative to greedy decoding, respectively, and improves over the strongest baseline method, VISTA, by 1.9 and 0.2 points on the same metrics. Improvements are observed on all backbones, indicating that the method generalizes across the tested backbones. CaL-VCD produces responses of comparable length to standard greedy decoding (96.4 versus 99.3 tokens on average), indicating that 
the CHAIR gains are not attributable to shorter generations.

For AMBER (Table~\ref{tab:amber_results}), CaL-VCD improves the overall AMBER score by 6.3 points on average relative to greedy decoding while reducing instance-level CHAIR, hallucination rate, and cognition error. Coverage increases by 2.0 points on average, showing that the reduction in hallucination is not achieved through lower object coverage. Discriminative accuracy and F1 improve by 6.4 and 7.1 points on average, respectively, indicating that generative improvements do not incur a corresponding loss in answer correctness.

On the hallucination-related MME subsets (Table~\ref{tab:mme_results}), CaL-VCD raises the total score from 644.9 for the strongest competing methods, AGLA and PAI, to 651.6, with its largest gain over greedy decoding on counting. Averaged over the three backbones, it also improves the MMHal-Bench score by 0.27 points over greedy decoding and 0.17 points over the strongest complete baseline method, OPERA (Table~\ref{tab:mmhal_results}). 

\paragraph{Efficiency.} 
On AMBER under identical hardware and generation settings, CaL-VCD averages 314.3\,ms/token, corresponding to a $3.57\times$ slowdown relative to greedy decoding, and 2.55 additional forward passes per token. It is slower than VCD ($2.31\times$) and VISTA ($1.86\times$), but substantially faster than methods like OPERA ($9.59\times$). The overhead arises from candidate-conditioned counterfactuals and conditional visual-null passes. Nevertheless, gating limits localized calibration to 1.78 hesitant candidates per step on average rather than every top-$K$ candidate. Full timing results are provided in the Supplementary Material.

\paragraph{Generalization Benchmarks.} Table~\ref{tab:app_general_capability} reports results on MMStar (multiple-choice) \citep{chen2024we} and A-OKVQA (open-ended) \citep{schwenk2022okvqa} to assess capability preservation, rather than improvement. For LLaVA-1.5-7B, unchanged MMStar performance and a $+0.2$-point A-OKVQA gain indicate that CaL-VCD mitigates hallucination without degrading general multimodal capability.

\paragraph{Additional Model Architectures.} To assess transfer across newer architectures and model scales, Table~\ref{tab:additional_architectures} reports average POPE results on Qwen3-VL-8B-Instruct and the 13B variants of LLaVA-1.5 and InstructBLIP. CaL-VCD improves Accuracy and F1 by 1.9 and 2.2 points on Qwen3-VL, by 1.8 and 1.6 points on LLaVA-1.5-13B, and by 0.8 and 0.4 points on InstructBLIP-13B, indicating the method remains effective across further architectures and model scales.

\begin{table}[t]
\centering
\begingroup
\small
\setlength{\tabcolsep}{2mm}
\begin{tabular}{@{}lcc@{}}
\toprule
Method
& MMStar Acc.$\uparrow$
& A-OKVQA DA$\uparrow$ \\
\midrule
Greedy & 33.53 & 60.65 \\
\rowcolor{gray!10}
\textbf{CaL-VCD} & 33.53 & 60.87 \\
\bottomrule
\end{tabular}
\endgroup
\caption{
General capability preservation on LLaVA-1.5-7B using MMStar multiple-choice
accuracy and the standard direct-answer VQA score on the A-OKVQA validation
set.
}
\label{tab:app_general_capability}
\end{table}

\subsection{Ablation Studies}
\paragraph{Component Contributions.}
Table~\ref{tab:component_ablation} isolates the main components of CaL-VCD. Replacing candidate-conditioned counterfactuals with one shared step-level counterfactual reduces the total MME score by 20.0 points, with the largest drop on counting, supporting the need to localize evidence separately for competing candidates. Removing the hesitation gate lowers performance by 45.0 points, suggesting that ungated calibration can overcorrect non-hesitant candidates. The local-only variant (CaL-VCD without the visual-null persistence branch) remains 35.0 points above greedy decoding and accounts for most of the full method's improvement. Adding visual-null suppression provides a further 5.0-point gain, while the null-only variant remains below the local-only and complete methods but still outperforms greedy decoding. The full method achieves the highest aggregate score while remaining balanced across all four categories. We extend this ablation to AMBER in the Supplementary Material.

\paragraph{Design Sensitivity.}
The Supplementary Material reports the hyperparameter and design analysis on MME and AMBER. On MME, performance remains stable for $K=10$--$20$, $\alpha=0.25$--$1.00$, and $\tau_h=0.02$--$0.12$. Smaller candidate sets and $\alpha=1.50$ reduce performance by 3.3--5.0 points. Among the hesitation measures, Variance, JSD, and margin yield identical aggregate scores. Gaussian blur performs best, while visual-null variants differ by at most 5.0 points. Under top-$p$ sampling, CaL-VCD improves the matched base model by 15.0 points. AMBER exhibits similar trends to MME. $\mathrm{C}_i$ varies by at most 1.1 and 0.7 points across hesitation measures and visual-null variants, respectively.

\begin{table}[t]
\centering
\begingroup
\small
\setlength{\tabcolsep}{1mm}
\begin{tabular}{@{}llcc@{}}
\toprule
Model & Method & Avg. Acc.$\uparrow$ & Avg. F1$\uparrow$ \\
\midrule
Qwen3-VL-8B-Instruct
    & Greedy
    & 88.80 & 88.27 \\
    & \cellcolor{gray!10}\textbf{CaL-VCD}
    & \cellcolor{gray!10}\textbf{90.70}
    & \cellcolor{gray!10}\textbf{90.43} \\
\midrule
LLaVA-1.5-13B
    & Greedy
    & 86.00 & 85.45 \\
    & \cellcolor{gray!10}\textbf{CaL-VCD}
    & \cellcolor{gray!10}\textbf{87.82}
    & \cellcolor{gray!10}\textbf{87.06} \\
\midrule
InstructBLIP-13B
    & Greedy
    & 82.43 & 82.85 \\
    & \cellcolor{gray!10}\textbf{CaL-VCD}
    & \cellcolor{gray!10}\textbf{83.19}
    & \cellcolor{gray!10}\textbf{83.20} \\
\bottomrule
\end{tabular}
\endgroup
\caption{
Averaged POPE results on a newer LVLM architecture and larger model
variants.
}
\label{tab:additional_architectures}
\end{table}

\begin{table}[t]
\centering
\begingroup
\small
\setlength{\tabcolsep}{0.05mm}
\begin{tabular}{@{}lccccc@{}}
\toprule
\multirow{2}{*}{Method}
& \multicolumn{2}{c}{Object-level}
& \multicolumn{2}{c}{Attribute-level}
& \multirow{2}{*}{Total $\uparrow$} \\
\cmidrule(lr){2-3}
\cmidrule(lr){4-5}
& Existence $\uparrow$ & Count $\uparrow$ & Position $\uparrow$
& Color $\uparrow$ & \\
\midrule
Greedy              & 185.0 & 128.3 & 128.3 & 170.0 & 611.6 \\
Step-local           & 185.0 & 148.3 & 133.3 & 165.0 & 631.6 \\
CaL-VCD w/o Hes.     & 180.0 & 128.3 & 128.3 & 170.0 & 606.6 \\
Local branch only    & 190.0 & 148.3 & 138.3 & 170.0 & 646.6 \\
Null branch only     & 190.0 & 148.3 & 133.3 & 170.0 & 641.6 \\
\rowcolor{gray!10}
\textbf{CaL-VCD}
                    & 190.0 & 158.3 & 133.3 & 170.0 & \textbf{651.6} \\
\bottomrule
\end{tabular}
\endgroup
\caption{
Ablation of the main CaL-VCD components on the MME benchmark. Step-local uses
one shared localized counterfactual for all hesitant candidates; all gating
remains candidate-wise. All other settings are held fixed.
}
\label{tab:component_ablation}
\end{table}

\section{Conclusion} 
We introduced candidate-level visual perturbation as a new perspective for hallucination mitigation in large vision-language models. Rather than applying one shared perturbation to the entire next-token distribution, this formulation allows competing candidate tokens to be evaluated against distinct localized visual evidence. Building on this idea, CaL-VCD selectively identifies hesitant candidates, constructs candidate-conditioned counterfactuals to estimate their localized visual sensitivity, and suppresses high-confidence predictions that persist under a visual-null input. Experiments across multiple benchmarks and model backbones show consistent reductions in hallucination while largely preserving general visual question-answering performance. Future work could reduce the cost of candidate-conditioned forward passes, improve adaptive candidate routing and visual-null construction, and extend candidate-level calibration to broader multimodal reasoning and generation tasks.

\section*{Acknowledgments}
The authors acknowledge the use of resources provided by the Isambard-AI National AI Research Resource (AIRR) \citep{mcintoshsmith2024isambard}. Isambard-AI is operated by the University of Bristol and is funded by the UK Government's Department for Science, Innovation and Technology (DSIT) via UK Research and Innovation; and the Science and Technology Facilities Council [ST/AIRR/I-A-I/1023].

\bibliography{aaai2027}

@article{alayrac2022flamingo,
  title={Flamingo: a visual language model for few-shot learning},
  author={Alayrac, Jean-Baptiste and Donahue, Jeff and Luc, Pauline and Miech, Antoine and Barr, Iain and Hasson, Yana and Lenc, Karel and Mensch, Arthur and Millican, Katherine and Reynolds, Malcolm and others},
  journal={Advances in Neural Information Processing Systems},
  volume={35},
  pages={23716--23736},
  year={2022}
}

@inproceedings{li2023blip,
  title={{BLIP-2}: Bootstrapping language-image pre-training with frozen image encoders and large language models},
  author={Li, Junnan and Li, Dongxu and Savarese, Silvio and Hoi, Steven},
  booktitle={International Conference on Machine Learning},
  pages={19730--19742},
  year={2023},
  organization={PMLR}
}

@inproceedings{zhu2024minigpt,
  title={{MiniGPT-4}: Enhancing Vision-Language Understanding with Advanced Large Language Models},
  author={Zhu, Deyao and Shen, Xiaoqian and Li, Xiang and Elhoseiny, Mohamed and others},
  booktitle={International Conference on Learning Representations},
  volume={2024},
  pages={18378--18394},
  year={2024}
}

@article{dai2023instructblip,
  title={{InstructBLIP}: Towards general-purpose vision-language models with instruction tuning},
  author={Dai, Wenliang and Li, Junnan and Li, Dongxu and Tiong, Anthony and Zhao, Junqi and Wang, Weisheng and Li, Boyang and Fung, Pascale N and Hoi, Steven},
  journal={Advances in Neural Information Processing Systems},
  volume={36},
  pages={49250--49267},
  year={2023}
}

@article{liu2023visual,
  title={Visual instruction tuning},
  author={Liu, Haotian and Li, Chunyuan and Wu, Qingyang and Lee, Yong Jae},
  journal={Advances in Neural Information Processing Systems},
  volume={36},
  pages={34892--34916},
  year={2023}
}

@article{hurst2024gpt,
  title={{GPT-4o} system card},
  author={Hurst, Aaron and Lerer, Adam and Goucher, Adam P and Perelman, Adam and Ramesh, Aditya and Clark, Aidan and Ostrow, AJ and Welihinda, Akila and Hayes, Alan and Radford, Alec and others},
  journal={arXiv preprint arXiv:2410.21276},
  year={2024}
}

@article{team2023gemini,
  title={Gemini: a family of highly capable multimodal models},
  author={Team, Gemini and Anil, Rohan and Borgeaud, Sebastian and Alayrac, Jean-Baptiste and Yu, Jiahui and Soricut, Radu and Schalkwyk, Johan and Dai, Andrew M and Hauth, Anja and Millican, Katie and others},
  journal={arXiv preprint arXiv:2312.11805},
  year={2023}
}

@inproceedings{rohrbach2018object,
  title={Object hallucination in image captioning},
  author={Rohrbach, Anna and Hendricks, Lisa Anne and Burns, Kaylee and Darrell, Trevor and Saenko, Kate},
  booktitle={Proceedings of the Conference on Empirical Methods in Natural Language Processing},
  pages={4035--4045},
  year={2018}
}

@inproceedings{li2023evaluating,
  title={Evaluating object hallucination in large vision-language models},
  author={Li, Yifan and Du, Yifan and Zhou, Kun and Wang, Jinpeng and Zhao, Xin and Wen, Ji-Rong},
  booktitle={Proceedings of the Conference on Empirical Methods in Natural Language Processing},
  pages={292--305},
  year={2023}
}

@article{wang2023amber,
  title={{AMBER}: An {LLM}-free Multi-dimensional Benchmark for {MLLMs} Hallucination Evaluation},
  author={Wang, Junyang and Wang, Yuhang and Xu, Guohai and Zhang, Jing and Gu, Yukai and Jia, Haitao and Wang, Jiaqi and Xu, Haiyang and Yan, Ming and Zhang, Ji and others},
  journal={arXiv preprint arXiv:2311.07397},
  year={2023}
}

@inproceedings{sun2024aligning,
  title={Aligning Large Multimodal Models with Factually Augmented {RLHF}},
  author={Sun, Zhiqing and Shen, Sheng and Cao, Shengcao and Liu, Haotian and Li, Chunyuan and Shen, Yikang and Gan, Chuang and Gui, Liangyan and Wang, Yu-Xiong and Yang, Yiming and others},
  booktitle={Findings of the Association for Computational Linguistics: ACL 2024},
  pages={13088--13110},
  year={2024}
}

@article{fu2025mme,
  title={{MME}: A comprehensive evaluation benchmark for multimodal large language models},
  author={Fu, Chaoyou and Chen, Peixian and Shen, Yunhang and Qin, Yulei and Zhang, Mengdan and Lin, Xu and Yang, Jinrui and Zheng, Xiawu and Li, Ke and Sun, Xing and others},
  journal={Advances in Neural Information Processing Systems},
  volume={38},
  year={2025}
}

@inproceedings{liu2024mitigating,
  title={Mitigating hallucination in large multi-modal models via robust instruction tuning},
  author={Liu, Fuxiao and Lin, Kevin and Li, Linjie and Wang, Jianfeng and Yacoob, Yaser and Wang, Lijuan},
  booktitle={International Conference on Learning Representations},
  volume={2024},
  pages={57689--57733},
  year={2024}
}

@inproceedings{xie2024v,
  title={{V-DPO}: Mitigating Hallucination in Large Vision Language Models via Vision-Guided Direct Preference Optimization},
  author={Xie, Yuxi and Li, Guanzhen and Xu, Xiao and Kan, Min-Yen},
  booktitle={Findings of the Association for Computational Linguistics: EMNLP 2024},
  pages={13258--13273},
  year={2024}
}

@inproceedings{zhou2024analyzing,
  title={Analyzing and mitigating object hallucination in large vision-language models},
  author={Zhou, Yiyang and Cui, Chenhang and Yoon, Jaehong and Zhang, Linjun and Deng, Zhun and Finn, Chelsea and Bansal, Mohit and Yao, Huaxiu},
  booktitle={International Conference on Learning Representations},
  volume={2024},
  pages={56969--56998},
  year={2024}
}

@inproceedings{huang2024opera,
  title={{OPERA}: Alleviating hallucination in multi-modal large language models via over-trust penalty and retrospection-allocation},
  author={Huang, Qidong and Dong, Xiaoyi and Zhang, Pan and Wang, Bin and He, Conghui and Wang, Jiaqi and Lin, Dahua and Zhang, Weiming and Yu, Nenghai},
  booktitle={Proceedings of the IEEE/CVF Conference on Computer Vision and Pattern Recognition},
  pages={13418--13427},
  year={2024}
}

@inproceedings{leng2024mitigating,
  title={Mitigating object hallucinations in large vision-language models through visual contrastive decoding},
  author={Leng, Sicong and Zhang, Hang and Chen, Guanzheng and Li, Xin and Lu, Shijian and Miao, Chunyan and Bing, Lidong},
  booktitle={Proceedings of the IEEE/CVF Conference on Computer Vision and Pattern Recognition},
  pages={13872--13882},
  year={2024}
}

@inproceedings{wang2024mitigating,
  title={Mitigating hallucinations in large vision-language models with instruction contrastive decoding},
  author={Wang, Xintong and Pan, Jingheng and Ding, Liang and Biemann, Chris},
  booktitle={Findings of the Association for Computational Linguistics: ACL 2024},
  pages={15840--15853},
  year={2024}
}

@inproceedings{chen2024halc,
  title = {{HALC}: Object Hallucination Reduction via Adaptive Focal-Contrast Decoding},
  author = {Chen, Zhaorun and Zhao, Zhuokai and Luo, Hongyin and
  Yao, Huaxiu and Li, Bo and Zhou, Jiawei},
  booktitle = {Proceedings of the 41st International Conference on Machine Learning},
  series    = {Proceedings of Machine Learning Research},
  volume    = {235},
  pages     = {7824--7846},
  publisher = {PMLR},
  year      = {2024}
}

@inproceedings{li2026saver,
  title={{SAVER}: Mitigating hallucinations in large vision-language models via style-aware visual early revision},
  author={Li, Zhaoxu and Kong, Chenqi and Yu, Yi and Wu, Qiangqiang and Jiang, Xinghao and Cheung, Ngai-Man and Wen, Bihan and Kot, Alex and Jiang, Xudong},
  booktitle={Proceedings of the AAAI Conference on Artificial Intelligence},
  volume={40},
  pages={35617--35625},
  year={2026}
}

@article{liu2026htdc,
  title={{HTDC}: Hesitation-Triggered Differential Calibration for Mitigating Hallucination in Large Vision-Language Models},
  author={Liu, Xinyun},
  journal={arXiv preprint arXiv:2604.12115},
  year={2026}
}

@inproceedings{woo2025don,
  title={Don’t miss the forest for the trees: Attentional vision calibration for large vision language models},
  author={Woo, Sangmin and Kim, Donguk and Jang, Jaehyuk and Choi, Yubin and Kim, Changick},
  booktitle={Findings of the Association for Computational Linguistics: ACL 2025},
  pages={1927--1951},
  year={2025}
}

@inproceedings{li2026cross,
  title={Cross-Modal Attention Calibration for LVLM Hallucination Mitigation},
  author={Li, Jiaming and Zhang, Jiacheng and Jie, Zequn and Ma, Lin and Li, Ming and Luo, Xiaonan and Li, Guanbin},
  booktitle={Proceedings of the IEEE/CVF Conference on Computer Vision and Pattern Recognition},
  pages={40186--40196},
  year={2026}
}

@inproceedings{jo2026attention,
  title = {{Attention-Space Contrastive Guidance} for Efficient
  Hallucination Mitigation in {LVLMs}},
  author = {Jo, Yujin and Bae, Sangyoon and Kim, Taesup},
  booktitle = {Proceedings of the IEEE/CVF Conference on Computer Vision and Pattern Recognition Findings},
  pages = {9706--9715},
  year= {2026}
}

@inproceedings{huo2024self,
  title = {{Self-Introspective Decoding}: Alleviating Hallucinations for Large Vision-Language Models},
  author = {Huo, Fushuo and Xu, Wenchao and Zhang, Zhong and Wang, Haozhao and Chen, Zhicheng and Zhao, Peilin},
  booktitle = {International Conference on Learning Representations},
  year = {2025}
}

@article{huang2026chasd,
  title={CHASD: Language Increment-Calibrated Contrastive Decoding against Hallucination in LVLMs},
  author={Huang, Xiaoyi and Zhang, Kejia and Luo, Zhiming},
  journal={arXiv preprint arXiv:2605.23344},
  year={2026}
}

@inproceedings{li2025hidden,
  title = {The Hidden Life of Tokens: Reducing Hallucination of Large
  Vision-Language Models via Visual Information Steering},
  author = {Li, Zhuowei and Shi, Haizhou and Gao, Yunhe and Liu, Di and
  Wang, Zhenting and Chen, Yuxiao and Liu, Ting and Zhao, Long and
  Wang, Hao and Metaxas, Dimitris N.},
  booktitle = {Proceedings of the 42nd International Conference on Machine Learning},
  series = {Proceedings of Machine Learning Research},
  volume = {267},
  pages = {35799--35819},
  publisher = {PMLR},
  year = {2025}
}

@article{fazli2026context,
  title={Context-Aware Decoding for Faithful Vision-Language Generation},
  author={Fazli, Mehrdad and Wei, Bowen and Zhu, Ziwei},
  journal={arXiv preprint arXiv:2601.05939},
  year={2026}
}

@inproceedings{liu2024improved,
  title={Improved baselines with visual instruction tuning},
  author={Liu, Haotian and Li, Chunyuan and Li, Yuheng and Lee, Yong Jae},
  booktitle={Proceedings of the IEEE/CVF conference on computer vision and pattern recognition},
  pages={26296--26306},
  year={2024}
}

@inproceedings{favero2024multi,
  title={Multi-modal hallucination control by visual information grounding},
  author={Favero, Alessandro and Zancato, Luca and Trager, Matthew and Choudhary, Siddharth and Perera, Pramuditha and Achille, Alessandro and Swaminathan, Ashwin and Soatto, Stefano},
  booktitle={Proceedings of the IEEE/CVF Conference on Computer Vision and Pattern Recognition},
  pages={14303--14312},
  year={2024}
}

@article{krishna2017visual,
  title={Visual {Genome}: Connecting language and vision using crowdsourced dense image annotations},
  author={Krishna, Ranjay and Zhu, Yuke and Groth, Oliver and Johnson, Justin and Hata, Kenji and Kravitz, Joshua and Chen, Stephanie and Kalantidis, Yannis and Li, Li-Jia and Shamma, David A and others},
  journal={International Journal of Computer Vision},
  volume={123},
  number={1},
  pages={32--73},
  year={2017},
  publisher={Springer}
}

@article{mcintoshsmith2024isambard,
  title   = {Isambard-AI: A Leadership Class Supercomputer Optimised
             Specifically for Artificial Intelligence},
  author  = {McIntosh-Smith, Simon and Alam, Sadaf R. and Woods, Christopher},
  journal = {arXiv preprint arXiv:2410.11199},
  year    = {2024},
  doi     = {10.48550/arXiv.2410.11199}
}

@inproceedings{lin2014microsoft,
  title={Microsoft {COCO}: Common objects in context},
  author={Lin, Tsung-Yi and Maire, Michael and Belongie, Serge and Hays, James and Perona, Pietro and Ramanan, Deva and Doll{\'a}r, Piotr and Zitnick, C Lawrence},
  booktitle={European Conference on Computer Vision},
  pages={740--755},
  year={2014},
  organization={Springer}
}

@article{bai2025qwen3,
  title={{Qwen3-VL} technical report},
  author={Bai, Shuai and Cai, Yuxuan and Chen, Ruizhe and Chen, Keqin and Chen, Xionghui and Cheng, Zesen and Deng, Lianghao and Ding, Wei and Gao, Chang and Ge, Chunjiang and others},
  journal={arXiv preprint arXiv:2511.21631},
  year={2025}
}

@inproceedings{liu2024paying,
  title = {Paying More Attention to Image: A Training-Free Method for Alleviating Hallucination in {LVLMs}},
  author={Liu, Shi and Zheng, Kecheng and Chen, Wei},
  booktitle={European Conference on Computer Vision},
  pages={125--140},
  year={2024},
  organization={Springer}
}

@inproceedings{chuang2024dola,
  title={{DoLa}: Decoding by contrasting layers improves factuality in large language models},
  author={Chuang, Yung-Sung and Xie, Yujia and Luo, Hongyin and Kim, Yoon and Glass, James R and He, Pengcheng},
  booktitle={International Conference on Learning Representations},
  volume={2024},
  pages={54158--54183},
  year={2024}
}

@inproceedings{an2025mitigating,
  title={Mitigating object hallucinations in large vision-language models with assembly of global and local attention},
  author={An, Wenbin and Tian, Feng and Leng, Sicong and Nie, Jiahao and Lin, Haonan and Wang, QianYing and Chen, Ping and Zhang, Xiaoqin and Lu, Shijian},
  booktitle={Proceedings of the Computer Vision and Pattern Recognition Conference},
  pages={29915--29926},
  year={2025}
}

@article{chen2024we,
  title={Are we on the right way for evaluating large vision-language models?},
  author={Chen, Lin and Li, Jinsong and Dong, Xiaoyi and Zhang, Pan and Zang, Yuhang and Chen, Zehui and Duan, Haodong and Wang, Jiaqi and Qiao, Yu and Lin, Dahua and others},
  journal={Advances in Neural Information Processing Systems},
  volume={37},
  pages={27056--27087},
  year={2024}
}

@inproceedings{schwenk2022okvqa,
  title={{A-OKVQA}: A benchmark for visual question answering using world knowledge},
  author={Schwenk, Dustin and Khandelwal, Apoorv and Clark, Christopher and Marino, Kenneth and Mottaghi, Roozbeh},
  booktitle={European Conference on Computer Vision},
  pages={146--162},
  year={2022},
  organization={Springer}
}

@techreport{OpenAI2026GPT54,
  author = {{OpenAI}},
  title = {{GPT-5.4 Thinking System Card}},
  institution = {OpenAI},
  type = {System Card},
  year = {2026},
  month = mar,
}

@inproceedings{kang2025see,
  title={See what you are told: Visual attention sink in large multimodal models},
  author={Kang, Seil and Kim, Jinyeong and Kim, Junhyeok and Hwang, Seong Jae},
  booktitle={International Conference on Learning Representations},
  volume={2025},
  pages={87676--87703},
  year={2025}
}

@inproceedings{xi2026cluetracer,
  title={ClueTracer: Question-to-Vision Clue Tracing for Training-Free Hallucination Suppression in Multimodal Reasoning},
  author={Xi, Gongli and Wang, Kun and Gao, Zeming and Yi, Huahui and Lu, Haolang and Wei, Qianshan and Tian, Ye and Wang, Wendong},
  booktitle={Proceedings of the Conference on Empirical Methods in Natural Language Processing},
  pages={35476--35502},
  year={2026}
}

\clearpage
\appendix

\twocolumn[
    \begin{center}
        {\LARGE\bfseries Supplementary Material\par}
    \end{center}
]

\section{Additional Methodological Analysis}

\subsection{Candidate Selection Analysis}

\paragraph{Initial Candidate-set Coverage.}
To examine the coverage of the top-$K$ candidates, we measure the presence of reference-answer initial tokens on A-OKVQA. At $K=10$, a reference-answer initial token appears in the candidate pool in $89.4\%$ of evaluated cases. The candidate-set size restricts the scope of calibration, not the set of tokens that can be selected during decoding.

\paragraph{Hesitation and Candidate Correctness.}
We examine candidate-level hesitation on MME by separating correct and incorrect answer candidates. Localized calibration is applied to $41.2\%$ of correct candidates and $35.3\%$ of incorrect candidates. Although $58.8\%$ of correct candidates are not selected for localized calibration, they remain selectable during final decoding. These findings are consistent with hesitation acting as a measure of layer-wise prediction instability rather than candidate correctness. The MME ablation in the main paper further shows that removing hesitation gating reduces the total score by $45.0$ points, suggesting that selective calibration can avoid unnecessary or harmful corrections.

\paragraph{Visual-Null Activation and Complementarity.}
We analyze the activation of the visual-null branch and its overlap with the hesitation branch on MME. Visual-null suppression is activated at $37.3\%$ of evaluated decoding steps, and the candidate-level overlap between the two branches is $47.1\%$. Among candidates selected by the visual-null branch, $23.4\%$ are not selected by the hesitation gate. This indicates that visual-null suppression identifies additional candidates beyond those selected through layer-wise instability. The component ablation in the main paper complements this analysis, with the visual-null branch contributing a further $5.0$ MME points over the local-only variant.

\subsection{Candidate-level Localization Analysis}

\paragraph{Candidate-specific Mask Diversity.}
To quantify the spatial differences between candidate-conditioned counterfactuals, we measure pairwise mask overlap for distinct candidates at the same decoding step on AMBER. Given two binarized masks $B_t^{(c_i)}$ and $B_t^{(c_j)}$, the mask distance is defined as
\begin{equation}
\
 d_{\mathrm{IoU}}(c_i,c_j)
 =1-\frac{|B_t^{(c_i)}\cap B_t^{(c_j)}|}
 {|B_t^{(c_i)}\cup B_t^{(c_j)}|}.
\end{equation}
The mean pairwise IoU distance is $0.443$, indicating that competing candidates can focus on distinct spatial regions within the same decoding step, supporting the candidate-level formulation.

\paragraph{Spatial Relevance of Candidate-conditioned Attention.}
We further examine the spatial relevance of candidate-conditioned attention using a subset of MS-COCO object annotations. For each annotated object on MS-COCO, we compare the attention density it receives from its corresponding candidate with that of a competing candidate. In $94.8\%$ of comparisons, the corresponding candidate assigns greater attention density to the annotated region than the competing candidate.

\subsection{Evaluation Benchmarks}

\paragraph{POPE.}
POPE \citep{li2023evaluating} evaluates object hallucination using binary yes/no questions. We report Accuracy and F1 on the random, popular, and adversarial splits, with each having approximately 3000 question-answer pairs. Accuracy measures the overall proportion of correct yes/no predictions, while F1 balances precision and recall for object-existence prediction.

\paragraph{CHAIR.}
CHAIR \citep{rohrbach2018object} evaluates object hallucination in open-ended image descriptions. We implement this on a subset of the MS-COCO dataset \citep{lin2014microsoft}, consisting of 500 evaluation instances. We report sentence-level hallucination, instance-level hallucination, and average caption length. Sentence-level CHAIR measures the proportion of generated captions that contain at least one hallucinated object:
\[
\mathrm{CHAIR}_s =
\frac{|\{\mbox{\scriptsize captions with hallucinated objects}\}|}
{|\{\mbox{\scriptsize all captions}\}|}.
\]
Instance-level CHAIR measures the fraction of mentioned objects that are hallucinated:
\[
\mathrm{CHAIR}_i =
\frac{|\{\mbox{\scriptsize hallucinated object mentions}\}|}
{|\{\mbox{\scriptsize all mentioned object mentions}\}|}.
\]
We also compare average caption length to distinguish hallucination reduction from simply producing shorter captions. 

\paragraph{AMBER.}
AMBER \citep{wang2023amber} evaluates hallucination under both generative and discriminative settings. In the generative setting, there are 1,004 evaluation instances, with CHAIR measuring hallucinated object mentions, Cover measuring the proportion of annotated objects mentioned in the response, Hal measuring the proportion of responses containing at least one hallucinated object, and Cog measuring the proportion of extracted object mentions that match AMBER's hallucinatory target objects. In the discriminative setting, there are 14,216 evaluation instances, with the model answering yes/no questions. This reports Accuracy and F1. We additionally report the overall AMBER score:
\[
\mathrm{Score}_{\mathrm{AMBER}}
=
\frac{(100-\mathrm{CHAIR}_i)+\mathrm{F1}}{2}.
\]

\paragraph{MME.}
For MME \citep{fu2025mme}, this dataset contains 2374 samples across 14 subtasks, and we focus on hallucination-related perception categories, including existence, count, position, and color. Each image is paired with two yes/no questions. Following the official MME protocol, the score for category $c$ is computed as the sum of question-level accuracy and image-level accuracy$+$:
\[
S_c =
100\cdot \mathrm{Acc}_c
+
100\cdot \mathrm{Acc}^{+}_c,
\]
where $\mathrm{Acc}_c$ measures whether individual questions are answered correctly, and $\mathrm{Acc}^{+}_c$ requires both paired questions for the same image to be answered correctly. We report the category scores $S_c$ and their sum:
\[
\mathrm{Score}_{\mathrm{MME}}
=
\sum_{c\in\mathcal{C}} S_c,
\]
where $\mathcal{C}$ denotes the evaluated hallucination-related categories.

\paragraph{MMHal-Bench.}
MMHal-Bench \citep{sun2024aligning} evaluates hallucination in open-ended multimodal responses using an LLM-based evaluation protocol. We report the overall score and hallucination rate. Score measures response quality, while HalRate measures the proportion of responses judged to contain hallucination. We follow the official evaluation protocol and use the standard evaluator prompt without modification, with GPT-5.4 Mini \citep{OpenAI2026GPT54} acting as the judge. The judge receives the question, model response, and ground-truth, and provides a rating from 0 to 6 (6 being the highest) and short explanation. Given $N=96$ evaluated samples, the overall score is computed as:
\[
\mathrm{Score}
=
\frac{1}{N}
\sum_{j=1}^{N} s_j,
\]
where $s_j$ is the score assigned by the LLM-based judge to response $j$. The hallucination rate is computed as:
\[
\mathrm{HalRate}
=
\frac{1}{N}
\sum_{j=1}^{N}  \mathbb{I}[s_j < 3],
\]
where $\mathbb{I}[\cdot]$ is the indicator function. A response is counted toward HalRate when its judge score is below 3.

\paragraph{General Capability Preservation Benchmarks.}
To assess general multimodal capability preservation rather than hallucination, we additionally evaluate on benchmarks MMStar and A-OKVQA. \textbf{MMStar} \citep{chen2024we} consists of 1,500 visually dependent samples across six core capabilities: coarse perception, fine-grained perception, instance reasoning, logical reasoning, science and technology, and mathematics. We report multiple-choice accuracy. \textbf{A-OKVQA} \citep{schwenk2022okvqa} evaluates visual question answering requiring commonsense reasoning and world knowledge beyond the image itself. We evaluate on the validation set, consisting of 1,145 instances, and report the standard direct-answer VQA score (DA).

\subsection{Implementation and Reproducibility Details}
This section includes implementation details which are relevant for reproducibility, but were not covered within the paper.

\paragraph{Models}
The main experiments use LLaVA-1.5 \citep{liu2024improved}, InstructBLIP \citep{dai2023instructblip}, and MiniGPT-4 \citep{zhu2024minigpt}, while additional transfer experiments use Qwen3-VL-8B-Instruct \citep{bai2025qwen3} and the 13B variants of LLaVA-1.5 and InstructBLIP. Table~\ref{tab:model_checkpoints} lists the exact checkpoints. All models are evaluated without additional training or fine-tuning.
\begin{table}[t]
\centering
\begingroup
\small
\setlength{\tabcolsep}{1mm}
\begin{tabular}{@{}ll@{}}
\toprule
Model & Checkpoint \\
\midrule
LLaVA-1.5-7B & llava-hf/llava-1.5-7b-hf \\
LLaVA-1.5-13B & llava-hf/llava-1.5-13b-hf \\
InstructBLIP-7B & Salesforce/instructblip-vicuna-7b \\
InstructBLIP-13B & Salesforce/instructblip-vicuna-13b \\
MiniGPT-4 & Vision-CAIR-Admin/minigpt4 \\
Qwen3-VL-8B-Instruct & Qwen/Qwen3-VL-8B-Instruct \\
\bottomrule
\end{tabular}
\endgroup
\caption{Model checkpoints used in our experiments.}
\label{tab:model_checkpoints}
\end{table}

\paragraph{Generation Settings}
Unless otherwise specified, methods use deterministic greedy decoding or their
official decoding procedures. For CHAIR, we use the prompt ``Please describe this image in detail.'' with a maximum generation length of 512 tokens. For POPE, AMBER, MME, and MMHal-Bench, we follow the official prompts and evaluation protocols. All primary results use deterministic decoding with fixed
evaluation inputs. Each reported result is obtained from one complete
benchmark evaluation.

\paragraph{Hyperparameter Selection.}
Default hyperparameters for our implementation were selected based on experiments on subsets of POPE and AMBER to balance performance across discriminative and generative tasks. These settings were subsequently set across evaluation benchmarks.

\paragraph{Candidate Filtering.}
As mentioned in the main paper, candidate filtering function $\mathcal{F}$ in Equation~(1) is applied before either branch of the methodology is applied. Filtering operates on individual candidates, including subwords. Candidate token strings are lowercased, tokenizer whitespace markers and punctuation are removed, and whitespace is collapsed. Empty strings and common function candidate tokens are excluded.

\paragraph{Visual Vocabulary.}
For the visual-null branch, the visual vocabulary $\mathcal{V}_{\mathrm{vis}}$ is constructed from COCO and Visual Genome object, attribute, and relation terms. Entries are normalized and deduplicated. Multiword phrases contribute both the complete phrase and their constituent words, with empty strings, common function tokens, and entries below the minimum token length excluded.

\paragraph{Computing Infrastructure.} Experiments used NVIDIA GH200 Grace Hopper Superchips, each comprising a 72-core NVIDIA Grace CPU with 120\,GB of CPU memory and an NVIDIA H100 GPU with 96\,GB of GPU memory. The environment used SUSE Linux Enterprise Server 15 SP6, Python 3.10.20, PyTorch 2.10.0, Transformers 5.9.0, and the PyTorch CUDA 12.9 runtime. Experiments were conducted using the Isambard-AI National AI Research Resource~\citep{mcintoshsmith2024isambard}.

\section{Additional Experiments}

\subsection{Ablation Studies}
\paragraph{Component Contributions on AMBER.}
To further assess the contributions of the main CaL-VCD components in open-ended generation, we extend the MME component ablation in the main paper to AMBER. As shown in Table~\ref{tab:app_amber_component_ablation}, CaL-VCD reduces instance-level CHAIR from $7.3$ to $5.8$ and hallucination rate from $31.1$ to $26.1$ relative to Step-local. These results correlate with the $20.0$-point improvement on MME and support the candidate-level formulation across discriminative and generative settings. Removing the hesitation gate increases $\mathrm{C}_i$ by $2.4$ points, further showing the importance of selective calibration. Both branches independently reduce $\mathrm{C}_i$ relative to greedy decoding, while their combination yields the largest reduction.

\begin{table}[t]
\centering
\begingroup
\small
\setlength{\tabcolsep}{1.5mm}
\begin{tabular}{@{}lcccc@{}}
\toprule
Method
& $\mathrm{C}_i\downarrow$
& Cov.$\uparrow$
& Hal.$\downarrow$
& Cog.$\downarrow$ \\
\midrule
Greedy              & 8.1 & 48.5 & 27.8 & 2.8 \\
Step-local          & 7.3 & 49.2 & 31.1 & 2.8 \\
CaL-VCD w/o Hes.    & 8.2 & 48.4 & 31.7 & 3.2 \\
Local branch only   & 6.9 & 49.2 & 29.6 & 3.2 \\
Null branch only    & 7.5 & 49.3 & 31.1 & 3.7 \\
\rowcolor{gray!10}
\textbf{CaL-VCD}    & 5.8 & 51.7 & 26.1 & 2.5 \\
\bottomrule
\end{tabular}
\endgroup
\caption{
Ablation of the main CaL-VCD components on AMBER generative
evaluation using LLaVA-1.5-7B. Step-local uses one shared localized
counterfactual for all hesitant candidates; all gating
remains candidate-wise. All other settings are held fixed.
}
\label{tab:app_amber_component_ablation}
\end{table}

\begin{table*}[t]
\centering
\begingroup
\small
\setlength{\tabcolsep}{1.5mm}
\begin{tabular}{@{}llccccccccc@{}}
\toprule
\multirow{3}{*}{Ablation}
& \multirow{3}{*}{Setting}
& \multicolumn{5}{c}{MME}
& \multicolumn{4}{c}{AMBER Generative} \\
\cmidrule(lr){3-7}
\cmidrule(l){8-11}
& & \multicolumn{2}{c}{Object-level}
& \multicolumn{2}{c}{Attribute-level}
& \multirow{2}{*}{Total $\uparrow$}
& \multirow{2}{*}{$\mathrm{C}_i\downarrow$}
& \multirow{2}{*}{Cov.$\uparrow$}
& \multirow{2}{*}{Hal.$\downarrow$}
& \multirow{2}{*}{Cog.$\downarrow$} \\
\cmidrule(lr){3-4}
\cmidrule(lr){5-6}
& & Exist.$\uparrow$
& Count $\uparrow$
& Pos.$\uparrow$
& Color $\uparrow$
& & & & & \\
\midrule

Top-$K$
    & $K=3$
    & 185.0 & 160.0 & 133.3 & 170.0 & 648.3
    & 6.6 & 52.0 & 26.1 & 2.8 \\

    & $K=5$
    & 185.0 & 158.3 & 133.3 & 170.0 & 646.6
    & 6.4 & 51.6 & 28.1 & 2.7 \\

    & \cellcolor{gray!10}$K=10$
    & \cellcolor{gray!10}190.0
    & \cellcolor{gray!10}158.3
    & \cellcolor{gray!10}133.3
    & \cellcolor{gray!10}170.0
    & \cellcolor{gray!10}651.6
    & \cellcolor{gray!10}5.8
    & \cellcolor{gray!10}51.7
    & \cellcolor{gray!10}26.1
    & \cellcolor{gray!10}2.5 \\

    & $K=20$
    & 190.0 & 158.3 & 133.3 & 170.0 & 651.6
    & 6.2 & 51.8 & 26.9 & 2.8 \\

\midrule

Weight
    & $\alpha=0.25$
    & 190.0 & 153.3 & 133.3 & 175.0 & 651.6
    & 6.0 & 50.2 & 27.6 & 3.2 \\

    & $\alpha=0.50$
    & 190.0 & 153.3 & 133.3 & 175.0 & 651.6
    & 6.2 & 50.7 & 28.4 & 3.3 \\

    & \cellcolor{gray!10}$\alpha=1.00$
    & \cellcolor{gray!10}190.0
    & \cellcolor{gray!10}158.3
    & \cellcolor{gray!10}133.3
    & \cellcolor{gray!10}170.0
    & \cellcolor{gray!10}651.6
    & \cellcolor{gray!10}5.8
    & \cellcolor{gray!10}51.7
    & \cellcolor{gray!10}26.1
    & \cellcolor{gray!10}2.5 \\

    & $\alpha=1.50$
    & 190.0 & 158.3 & 133.3 & 165.0 & 646.6
    & 5.8 & 49.8 & 25.6 & 3.0 \\

\midrule

Threshold
    & $\tau_h=0.00$
    & 180.0 & 128.3 & 128.3 & 170.0 & 606.6
    & 8.2 & 48.4 & 31.7 & 3.2 \\

    & $\tau_h=0.02$
    & 190.0 & 158.3 & 133.3 & 170.0 & 651.6
    & 6.5 & 49.9 & 27.2 & 2.5 \\

    & \cellcolor{gray!10}$\tau_h=0.04$
    & \cellcolor{gray!10}190.0
    & \cellcolor{gray!10}158.3
    & \cellcolor{gray!10}133.3
    & \cellcolor{gray!10}170.0
    & \cellcolor{gray!10}651.6
    & \cellcolor{gray!10}5.8
    & \cellcolor{gray!10}51.7
    & \cellcolor{gray!10}26.1
    & \cellcolor{gray!10}2.5 \\

    & $\tau_h=0.08$
    & 190.0 & 158.3 & 133.3 & 170.0 & 651.6
    & 6.5 & 50.7 & 28.4 & 3.0 \\

    & $\tau_h=0.10$
    & 190.0 & 158.3 & 133.3 & 170.0 & 651.6
    & 6.5 & 50.4 & 27.2 & 2.9 \\

    & $\tau_h=0.12$
    & 190.0 & 153.3 & 133.3 & 170.0 & 646.6
    & 6.6 & 50.6 & 27.6 & 3.0 \\

\midrule

Measure
    & \cellcolor{gray!10}Variance
    & \cellcolor{gray!10}190.0
    & \cellcolor{gray!10}158.3
    & \cellcolor{gray!10}133.3
    & \cellcolor{gray!10}170.0
    & \cellcolor{gray!10}651.6
    & \cellcolor{gray!10}5.8
    & \cellcolor{gray!10}51.7
    & \cellcolor{gray!10}26.1
    & \cellcolor{gray!10}2.5 \\

    & JSD
    & 190.0 & 153.3 & 133.3 & 175.0 & 651.6
    & 6.5 & 49.9 & 28.4 & 2.8 \\

    & Agreement
    & 185.0 & 158.3 & 133.3 & 170.0 & 646.6
    & 6.4 & 50.1 & 28.4 & 3.2 \\

    & Margin
    & 185.0 & 158.3 & 133.3 & 175.0 & 651.6
    & 6.9 & 49.9 & 31.2 & 3.3 \\

\midrule

Perturbation
    & \cellcolor{gray!10}Gaussian blur
    & \cellcolor{gray!10}190.0
    & \cellcolor{gray!10}158.3
    & \cellcolor{gray!10}133.3
    & \cellcolor{gray!10}170.0
    & \cellcolor{gray!10}651.6
    & \cellcolor{gray!10}5.8
    & \cellcolor{gray!10}51.7
    & \cellcolor{gray!10}26.1
    & \cellcolor{gray!10}2.5 \\

    & Gray mask
    & 185.0 & 148.3 & 128.3 & 175.0 & 636.6
    & 5.8 & 50.1 & 24.0 & 2.5 \\

    & Zero mask
    & 190.0 & 143.3 & 133.3 & 170.0 & 636.6
    & 5.8 & 49.1 & 25.2 & 2.4 \\

    & Noise
    & 185.0 & 160.0 & 133.3 & 170.0 & 648.3
    & 6.6 & 49.2 & 27.2 & 3.3 \\

\midrule

Visual-Null
    & \cellcolor{gray!10}Uniform Gray
    & \cellcolor{gray!10}190.0
    & \cellcolor{gray!10}158.3
    & \cellcolor{gray!10}133.3
    & \cellcolor{gray!10}170.0
    & \cellcolor{gray!10}651.6
    & \cellcolor{gray!10}5.8
    & \cellcolor{gray!10}51.7
    & \cellcolor{gray!10}26.1
    & \cellcolor{gray!10}2.5 \\

    & Uniform Black
    & 190.0 & 158.3 & 133.3 & 170.0 & 651.6
    & 5.7 & 50.1 & 28.0 & 2.8 \\

    & Gaussian Noise
    & 185.0 & 158.3 & 133.3 & 175.0 & 651.6
    & 5.5 & 50.2 & 27.6 & 2.8 \\

    & Shuffled tokens
    & 190.0 & 148.3 & 138.3 & 180.0 & 656.6
    & 6.2 & 49.8 & 28.0 & 2.7 \\

    & Zeroed Embed.
    & 185.0 & 148.3 & 138.3 & 180.0 & 651.6
    & 5.6 & 49.7 & 27.6 & 2.8 \\

\midrule

    & Greedy
    & 185.0 & 128.3 & 128.3 & 170.0 & 611.6
    & 8.1 & 48.5 & 27.8 & 2.8 \\

Decoding
    & \cellcolor{gray!10}Greedy + Ours
    & \cellcolor{gray!10}190.0
    & \cellcolor{gray!10}158.3
    & \cellcolor{gray!10}133.3
    & \cellcolor{gray!10}170.0
    & \cellcolor{gray!10}651.6
    & \cellcolor{gray!10}5.8
    & \cellcolor{gray!10}51.7
    & \cellcolor{gray!10}26.1
    & \cellcolor{gray!10}2.5 \\

    & Top-$p$
    & 185.0 & 148.3 & 113.3 & 150.0 & 596.6
    & 11.0 & 49.6 & 44.4 & 5.3 \\

    & Top-$p$ + Ours
    & 185.0 & 158.3 & 113.3 & 155.0 & 611.6
    & 10.8 & 49.3 & 38.4 & 4.6 \\

\bottomrule
\end{tabular}
\endgroup
\caption{
Hyperparameter and design ablations on the MME hallucination-related
perception subsets and AMBER generative evaluation
using LLaVA-1.5-7B. Gray cells indicate the default
CaL-VCD setting.
}
\label{tab:app_hyperparameter_ablations}
\end{table*}

\paragraph{Design Sensitivity on MME and AMBER.}
Using LLaVA-1.5-7B \citep{liu2023visual}, we conduct a one-at-a-time sensitivity analysis of CaL-VCD on MME \citep{fu2025mme} and AMBER generative \citep{wang2023amber}. Table~\ref{tab:app_hyperparameter_ablations} reports results obtained by varying the candidate-set size $K$, calibration weight $\alpha$, hesitation threshold $\tau_h$, hesitation measure, counterfactual perturbation, visual-null construction, and decoding strategy, while holding all other settings fixed.

\subsection{Inference Efficiency}
\label{sec:efficiency}

Table~\ref{tab:efficiency} compares the inference efficiency of CaL-VCD and the evaluated decoding baselines on LLaVA-1.5-7B. Latency is measured during autoregressive decoding and reported in milliseconds per generated token, computed by averaging the token-level latency measurements. Measurements are aggregated over all AMBER generative examples. Model initialization, image loading, and dataset preprocessing are excluded from timing. Extra FP denotes additional forward passes beyond the standard forward pass performed at each decoding step.

\begin{table}[t]
\centering
\begingroup
\small
\setlength{\tabcolsep}{1.6mm}
\begin{tabular}{@{}lccc@{}}
\toprule
Method
& Time$\downarrow$
& Slowdown$\downarrow$
& Extra FP$\downarrow$ \\
& (ms/token)
& ($\times$)
& (/token) \\
\midrule
Greedy & 88 & 1 & 0 \\
VCD    & 204 & 2.31 & 1 \\
OPERA    & 844 & 9.59 & 5 \\
VISTA  & 164 & 1.86 & -- \\
\rowcolor{gray!10}
\textbf{CaL-VCD}
       & 314.3 & 3.57 & 2.55 \\
\bottomrule
\end{tabular}
\endgroup
\caption{
Inference efficiency on LLaVA-1.5-7B. Results are measured under identical hardware and generation settings. Time is the average decoding latency per token, Slowdown is relative to greedy decoding, and Extra FP is the average number of additional forward passes per token.}
\label{tab:efficiency}
\end{table}

For the hesitation-gated candidate-localized calibration branch, we further examine candidate selection frequency on AMBER across the three main backbones. The average numbers of candidates undergoing localized calibration per decoding step are $1.78$, $1.24$, and $1.31$ for LLaVA-1.5-7B, InstructBLIP, and MiniGPT-4, respectively.

When comparing CaL-VCD to its Step-local variant under matched settings on LLaVA-1.5-7B, we observe decoding latency is $1.25\times$ that of Step-local due to the use of separate candidate-conditioned counterfactuals rather than one shared localized counterfactual.

\begin{figure}[t]
\centering
\includegraphics[width=0.9\columnwidth]{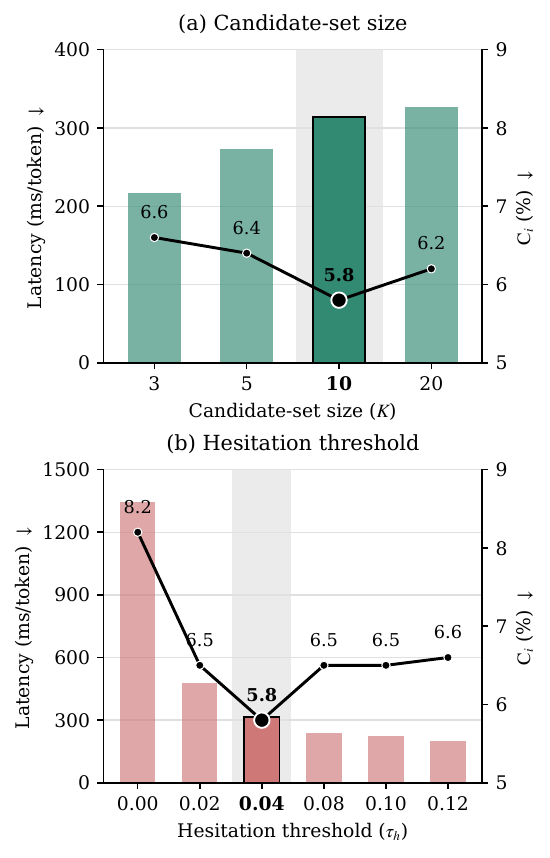}
\caption{Quality--latency trade-offs on AMBER generative evaluation when varying (top) the candidate-set size $K$ at fixed $\tau_h=0.04$ and (bottom) the hesitation threshold $\tau_h$ at fixed $K=10$. Bars indicate inference latency, while lines indicate $C_i$. Shaded regions denote the default configurations. Lower values are preferable for both metrics.}
\label{fig:app_amber_budget}
\end{figure}

We additionally analyse the quality--latency trade-off by varying the hesitation threshold $\tau_h$ and candidate-set size $K$. Figure~\ref{fig:app_amber_budget} illustrates that setting $\tau_h=0$ increases latency by $328.6\%$ and $\mathrm{C}_i$ by $2.4$ points, further suggesting that excessive calibration can introduce additional hallucinations. Stricter hesitation thresholds reduce latency by up to $37.0\%$, with increases in $\mathrm{C}_i$ of at most $0.8$ points relative to the default. Figure~\ref{fig:app_amber_budget} additionally shows that smaller candidate sets ($K=3,5$) reduce latency by $31.0\%$ and $13.2\%$, respectively, but increase $\mathrm{C}_i$, potentially due to the exclusion of visually grounded candidates from calibration. Increasing $K$ from $10$ to $20$ increases latency by $4.1\%$ and $\mathrm{C}_i$ by $0.4$ points, potentially introducing unnecessary calibration of hallucinated candidates, showing $K=10$ as the optimal value. These results highlight the importance of selective calibration and support the default settings of $K=10$ and $\tau_h=0.04$.

\subsection{Qualitative Analysis} 
\begin{figure*}[!t]
    \centering
    \includegraphics[width=\textwidth]{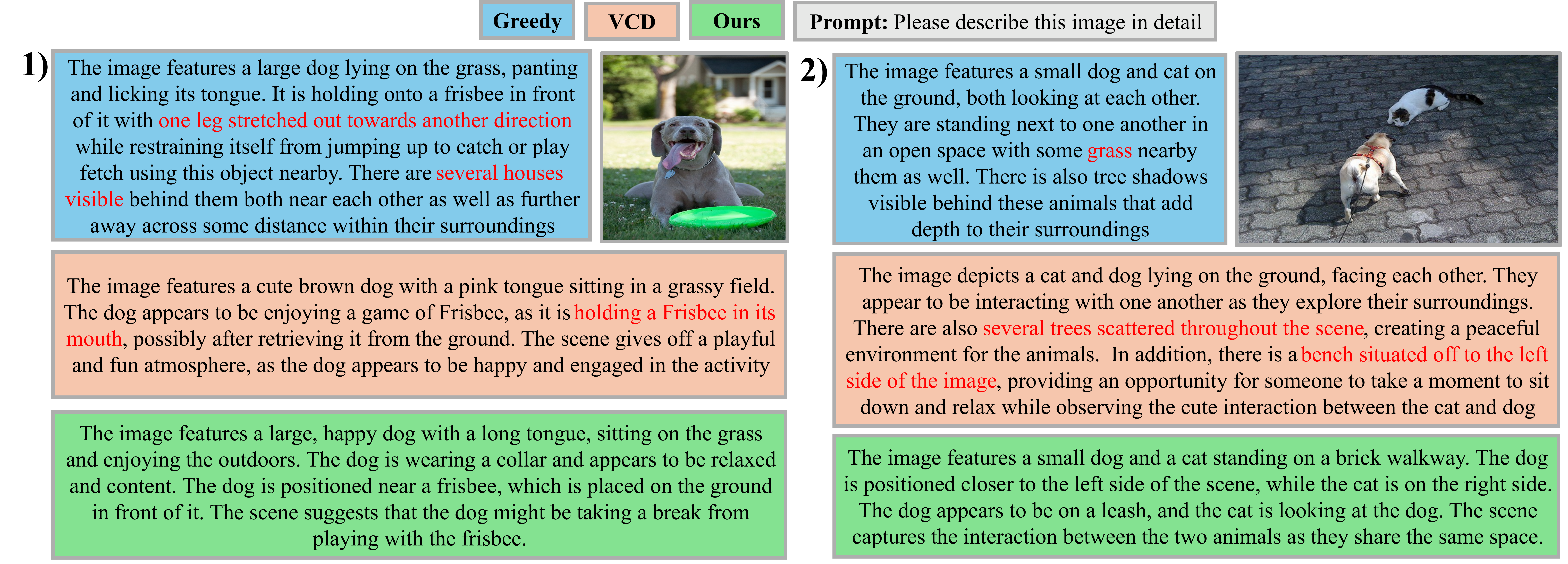}
    \caption{Qualitative comparisons between Greedy, VCD, and CaL-VCD under the same detailed-description prompt. Unsupported content is highlighted in red. In Example 1, greedy decoding and VCD introduce unsupported objects and background details, whereas CaL-VCD preserves the visually grounded description. In Example 2, CaL-VCD avoids unsupported scene elements and spatial details produced by the baselines.}
    \label{fig:app_qualitative_examples}
\end{figure*}

\paragraph{Open-ended Generation.}
The examples in Figure~\ref{fig:app_qualitative_examples} show how plausible scene priors can introduce unsupported details during open-ended generation. In Example~1, the baselines add details such as a Frisbee in the dog's mouth, whereas CaL-VCD remains grounded in the nearby Frisbee. In Example~2, the baselines introduce grass, trees, and a bench, while CaL-VCD preserves the visible dog--cat interaction and paved setting. Overall, CaL-VCD retains descriptive detail while  making fewer unsupported object and spatial claims.

\begin{figure}[t]
\centering
\includegraphics[width=\columnwidth]{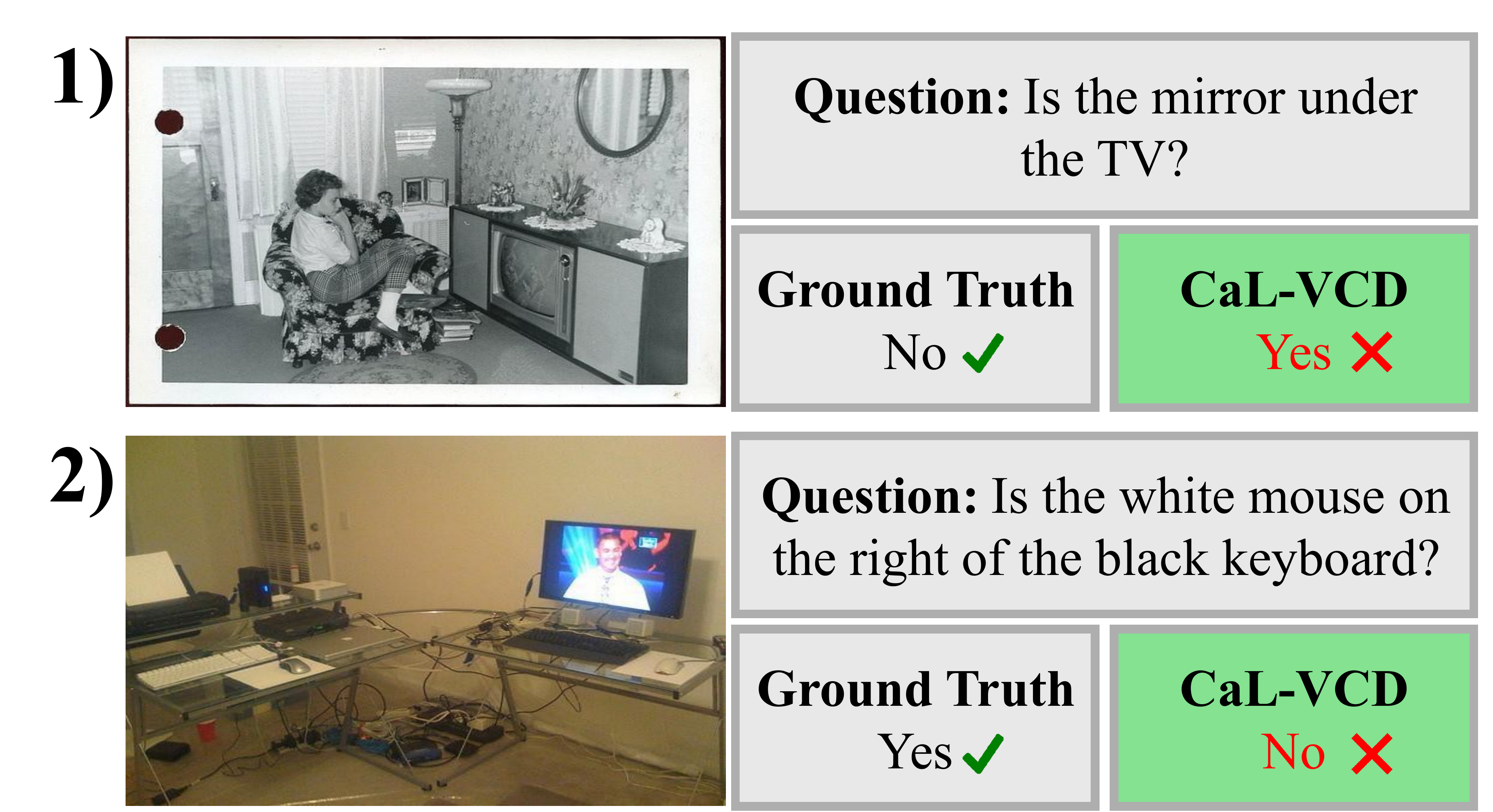}
\caption{Representative relational failure cases of CaL-VCD on MME, showing limitations in spatial reasoning even when the relevant objects are visible.}
\label{fig:app_relational_failures}
\end{figure}

\paragraph{Failure Cases.}
Visual sensitivity does not guarantee candidate correctness, particularly in relational cases where competing candidates depend on similar visual evidence. Figure~\ref{fig:app_relational_failures} illustrates cases where CaL-VCD fails to correctly determine spatial relationships despite the relevant objects being visible. While our method can boost relationally incorrect candidates, this is a common issue amongst attention-based methods, and during our first-token MME analysis, only two decisions change from correct to incorrect after calibration, suggesting harmful boosts are rare.

\section{Limitations and Future Work}
\label{app:limitations}

\paragraph{Candidate-set Coverage.}
CaL-VCD can only directly calibrate candidates that appear in the top-$K$ candidate set. If the visually correct token is absent from this set, it cannot receive a direct contrastive adjustment, although it remains selectable in the full-vocabulary decoding distribution. A stronger candidate proposal mechanism could improve calibration coverage.

\paragraph{Computational Cost.} CaL-VCD introduces additional computation because candidate-specific counterfactuals require extra forward passes. The gating of both branches reduces this cost, but a runtime increase remains. Future work could explore more efficient candidate routing and counterfactual construction.

\paragraph{Visual Localization and Relational Reasoning.}
The candidate-conditioned masks are decoding signals rather than ground-truth explanations, and they may be noisy for cluttered scenes, occlusions, or diffuse visual evidence. While the analysis on Spatial relevance and localized visual sensitivity is useful, it does not necessarily imply causal grounding or candidate correctness. Relational cases can therefore remain challenging: when multiple candidates correspond to visible objects but only one satisfies a relation such as left/right or front/behind, visual support alone may boost both candidates.

\paragraph{Logit-based Contrast.}
Localized contrastive effects are not invariant to candidate-specific logit shifts. Shift-invariant formulations remain future work.

\paragraph{Comparison with Related Methods.}
While we compared CaL-VCD results to extensively to prior methods, many relevant localised contrastive methods mentioned in the related work, such as CHASD, HTDC, and ACG, were not publicly available during our evaluations. Direct comparisons with these and other related methods, including AVISC, CMAC, and SAVER, remain future work.

\paragraph{Applicability and Evaluation Scope.}
CaL-VCD is training-free across compatible white-box LVLMs but requires access to intermediate decoder states, the language-model head, and visual-token attention. It is not directly applicable to black-box APIs that do not expose these signals.

\end{document}